\RequirePackage{fix-cm}
\documentclass{article}
\usepackage[preprint]{neurips_2026}
\usepackage{iftex}
\RequireXeTeX
\usepackage{fontspec}
\newfontfamily\zhfont{FandolSong-Regular.otf}[AutoFakeBold=2]
\XeTeXlinebreaklocale "zh"
\usepackage{url}
\usepackage{array}
\usepackage{booktabs}
\usepackage{float}
\usepackage{longtable}
\usepackage{colortbl}
\usepackage{tabularx}
\usepackage{amsmath}
\usepackage{amsfonts}
\usepackage{nicefrac}
\usepackage{microtype}
\usepackage{xcolor}
\usepackage{graphicx}
\usepackage{hyperref}

\newcommand{\zh}[1]{{\zhfont #1}}
\newcommand{\vone}{Keepace.ai~1.0}
\newcommand{\vfive}{Keepace.ai~1.5}
\newcommand{\dpop}{DPO\textsuperscript{+}}
\makeatletter
\renewcommand{\@notice}{}
\makeatother
\newcolumntype{L}[1]{>{\raggedright\arraybackslash}p{#1}}
\newcolumntype{Y}{>{\raggedright\arraybackslash}X}

\title{Keepace.ai 1.5: Better Workout Design by Internalizing Domain Expertise}

\author{%
  Keepace.ai Team \\
  \texttt{research@keep.com}
}

\begin{document}
\maketitle

\begin{abstract}
\vfive{}, the second release of our sports-and-health language model, designs a workout better than \vone{}, and the domain expertise behind the design is now held by the model instead of supplied by the prompt. \vone{} was given that expertise in a system prompt of about 15,800 characters for every course, and still broke the guidelines written there. What varies between requests and products belongs in the prompt; what holds for any coach belongs in the model. What stays in the prompt must then be followed as written, yet domain training wears instruction following away: \vone{} showed it, and the newer base we build on shows it again. We therefore post-train in three steps: \emph{repair} instruction following before any domain data is used, \emph{strengthen} the three core capabilities while guarding it, and \emph{internalize} the guidelines by on-policy self-distillation, in which the model reading the guidelines teaches itself to write without them. In Keep's production course-generation agent, the first draft of \vfive{} passes quality control on 76.5\% of 160 real requests, against 63.6\% for \vone{} on the same full prompt. With the guidelines deleted it still passes 74.2\%; on the two calls that draft the workout, \vone{} loses 12 to 17 points without them and \vfive{} about one. And the model stays configurable: one sentence in the prompt still changes a trained preference in most drafts. The mean score on the three core capabilities is 94.22 (\vone{}: 92.88). Instruction following is also above \vone{}: 88.35 against 85.21 on IFEval and 44.00 against 39.33 on IFBench.
\end{abstract}

\section{Introduction}
\label{sec:intro}

A good workout design needs two things. It must do what the request asks: the duration, the equipment, the level, and the body part the user chose, in the format and style the product wants. These change with every request and every product. And it must be built the way a coach would build it: a warm-up for what follows, a main block that does not keep moving the user between standing and the floor, a closing stretch that reaches the muscles trained. These do not change with the product. \vone{} \citep{keepace_v1_2026} adapted Qwen3.5-27B to three core sports-and-health capabilities: workout plan generation, knowledge QA, and personal sports data analysis. \vfive{}, the release this report describes, keeps all three. Its main claim is about designing a workout: it does so better than \vone{}, and the domain expertise behind the design is now held by the model instead of supplied by the prompt. In Keep's products a design reaches the user as a course, written by a multi-step agent and checked by quality control (QC), or as a written workout plan. The claim is about the design, and we test it mainly where a design becomes a course. Two lessons from \vone{} shaped the release.

\paragraph{Lesson one: the expertise lived in the prompt.}
\vone{} designs with expertise it is handed. The three model calls that write one course carry about 15,800 characters of system prompt. About 6,100 of them are coaching guidelines for the two calls that draft the workout, from the handbook that Keep's coaches and course editors maintain, and about 5,400 are house style for the title. The model still breaks guidelines it is shown: about a third of its first drafts fail QC, and each failed draft triggers a repair round that carries the guidelines again. This is not a weakness of \vone{} alone, since the strongest general-purpose models fail about as often on the same prompt. Showing a model a guideline does not make it design by one. A prompt holds two kinds of content. \emph{What varies} is the request and the configuration of a product, and the model should follow it as written. \emph{What holds} whatever the request and the product is domain expertise; it should not have to be written into every prompt, and a prompt author who is not a coach should not be able to get it wrong. The aim of \vfive{} is to move the second kind into the model: what varies goes in the prompt, and what holds goes in the model.

\paragraph{Lesson two: domain training wears away instruction following.}
Moving the expertise into the model makes following the prompt matter more. What remains in the prompt is what differs between requests and products, and it must be followed as written. The trained model also has habits of its own, and a product must still be able to change a trained-in preference, such as a rest length, with one sentence. Yet domain training works against instruction following. This is what \vone{} taught us: on two instruction-following benchmarks, in the non-thinking mode that production serves, the released model scores below the base it was trained from, 85.21 against 87.99 on IFEval \citep{ifeval2023} and 39.33 against 45.33 on IFBench \citep{ifbench2025}. Base models are replaced quickly, so we also moved to a newer one, Qwen3.8-27B, and met the same problem there. The newer base was strengthened for thinking, coding, and agentic work \citep{qwen38_27b_modelcard}, which is domain training of another kind, and it paid the same price: when it answers directly it follows instructions less well than its predecessor (80.59 and 35.67). The \vone{} recipe applied to it lowers both scores again, to 74.49 and 31.33. Instruction following therefore has to be a goal of training in its own right: repaired before any domain data is used, and guarded whenever domain data is added.

\begin{figure}[t]
\centering
\includegraphics[width=\textwidth]{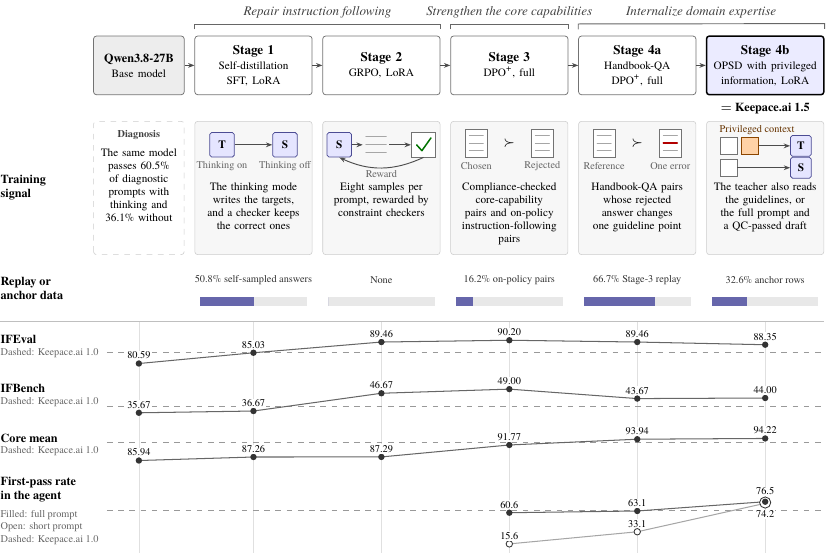}
\caption{\textbf{The \vfive{} recipe.} \emph{Top:} the stages that take Qwen3.8-27B to the release, grouped into the three steps; ``LoRA'' and ``full'' give the tuning mode, and \dpop{} is DPO with a likelihood term on the chosen answer (Section~\ref{sec:stage3}). \emph{Training signal:} where each stage gets its supervision. T and S mark teacher and student; in Stages~1 and~4b they are the same model, the teacher with thinking switched on (Stage~1) or with privileged context in its prompt (Stage~4b, Figure~\ref{fig:opsd}). \emph{Replay or anchor data:} the share of each stage's data whose job is to hold earlier abilities in place (Table~\ref{tab:data} in Appendix~\ref{app:config}, with the training configuration). \emph{Bottom:} scores after each stage, each strip on its own scale (Table~\ref{tab:trajectory}). Repair lifts instruction following, Strengthen lifts the core-capability mean, and Internalize lifts the first-pass rate in the agent, with the full prompt and with the guidelines deleted. Dashed lines mark \vone{}.}
\label{fig:overview}
\end{figure}

\paragraph{Three steps.}
\vfive{} is trained in three steps, four stages in all (Figure~\ref{fig:overview}), in an order that follows from the two lessons. \emph{Repair} (Stages~1 and~2) comes first, because the base has already lost instruction following and every later stage adds domain data: the non-thinking mode learns it back from the model's own thinking mode, and reinforcement learning with verifiable rewards extends the gain to constraint types it has not seen. \emph{Strengthen} (Stage~3) trains the three core capabilities, the step at which \vone{} lost its instruction following. Here the step is guarded: the data is trained in by preference optimization and not by supervised fine-tuning, every training answer is checked against its own system prompt, and the data carries instruction-following pairs sampled from the model itself. \emph{Internalize} (Stage~4) comes last, on a model that follows its prompt, and uses three kinds of data for three things. Preference pairs on questions that apply the handbook to concrete cases teach the guidelines themselves. On-policy self-distillation (OPSD) with privileged information brings them into what the model writes: the teacher is a frozen copy of the model that reads the guidelines, and the student writes without them. And real calls of the course-generation agent teach the model to write this way whether or not the prompt states the guidelines: the teacher reads the full prompt and a draft that passed QC, and the student reads the prompt with the guidelines deleted or, in one third of the calls, the full prompt. In Stages~1 and~4 alike the teacher is the model itself in better conditions, with thinking switched on or with the handbook in view. The data that holds earlier abilities in place comes from the model as well, wherever a stage allows.

\begin{figure}[t]
\centering
\includegraphics[width=\textwidth]{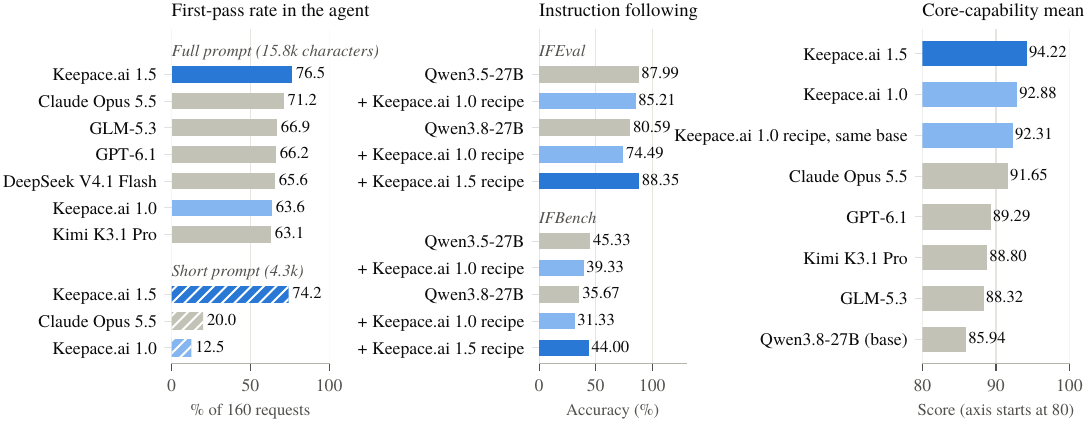}
\caption{\textbf{Headline results.} Left: first-pass rate in the production course-generation agent (160 real requests), for every model on the full prompt (solid) and for \vfive{}, Claude Opus 5.5, and \vone{} on the short prompt, from which the guidelines are deleted (hatched). Middle: instruction following in non-thinking mode; the \vone{} recipe lowers it on both bases, and the \vfive{} recipe restores it. Right: mean rubric score over the three core capabilities.}
\label{fig:headline}
\end{figure}

\paragraph{Results.}
Figure~\ref{fig:headline} summarizes the main results, which we report as four claims.

\emph{The design is better.} We measure a design by the \emph{first-pass rate}: the share of requests whose first draft passes QC in the production course-generation agent. On the same full prompt, \vfive{} reaches 76.5\% on 160 real requests, against 63.6\% for \vone{}. It is also above four of the five general-purpose models we tested and level with the strongest, Claude Opus 5.5, which reaches 71.2\%.

\emph{The expertise is in the model.} We treat internalization as something to measure. We run the agent again with a short prompt from which the guidelines are deleted, about 4,300 characters in place of 15,800, and call the drop in first-pass rate a model's \emph{prompt dependence}. \vfive{} still passes 74.2\%, a prompt dependence of 2.3 points, while \vone{} falls to 12.5\%, a prompt dependence of 51. The largest part of that fall is house style, a list of banned title words that the short prompt also drops. On the two drafting calls, which carry the coaching guidelines themselves, \vone{} loses 12 to 17 points and \vfive{} about one. Even a variant that never saw a short prompt in training passes 41.9\%, against 15.6\% before any training on the handbook.

\emph{The model stays configurable.} One sentence in the short prompt changes a trained preference in 85--95\% of drafts. A sentence against a coaching principle is followed less often (62.5\%), which is the direction we intend. Instruction following is above \vone{} on both benchmarks, 88.35 against 85.21 on IFEval and 44.00 against 39.33 on IFBench. \vone{} ended below the base it was trained from; \vfive{} ends about 8 points above its own.

\emph{The core capabilities are stronger, and not at the price \vone{} paid.} \vfive{} reaches a mean rubric score of 94.22, the highest of the 15 models we compare. The \vone{} recipe on the same base reaches 92.31 and ends with an IFBench of 31.33, where \vfive{} keeps 44.00.

Two things are stated plainly throughout. The gain in the agent comes from the last step, Internalize: before it, the model is level with \vone{} in the agent. Instruction following is what keeps the model configurable, not what makes the drafts better. And the last step is not free: IFBench falls from 49.00 to 44.00.

\paragraph{Contributions.}\mbox{}

\textbf{A model.} \vfive{} designs a workout better than \vone{} with the domain expertise held by the model, stays configurable by its prompt, and is stronger on the three core capabilities.

\textbf{A recipe.} ``Repair, strengthen, internalize'' adds domain training without giving up instruction following. The model's thinking mode repairs its direct mode. Preference optimization on checked data strengthens the core capabilities under guard. And the handbook is internalized through questions that apply it to concrete cases, which both train the expertise and test it, and through on-policy self-distillation with privileged information on the agent's own calls, with the full and the short prompt together.

\textbf{A measurement.} Prompt dependence tells whether expertise is in the model or in the prompt. We evaluate inside the production agent under its own QC, delete the guidelines from the prompt, and report the drop call by call, including for a model that never trained on the short prompt. A test of whether a prompt can still change what was trained in completes the picture.

\section{Setting and evaluation}
\label{sec:release}

\vfive{} keeps the three core capabilities of \vone{} \citep{keepace_v1_2026}: Chinese-language workout plan generation, sports-and-health knowledge QA, and personal sports data analysis. It also keeps the scope and safety boundaries of \vone{}, with no clinical diagnosis, rehabilitation prescription, or medication guidance. Two things are new. Following the system prompt of each product is now a goal of training and is measured in its own right, and inside Keep's course-generation agent the model must design from a prompt that no longer states the guidelines. This section describes the agent (Section~\ref{sec:agent}), defines domain expertise and the two prompts that test for it (Section~\ref{sec:tiers}), and sets out the evaluation (Section~\ref{sec:eval}).

\subsection{The course-generation agent}
\label{sec:agent}

\begin{figure}[t]
\centering
\includegraphics[width=0.92\textwidth]{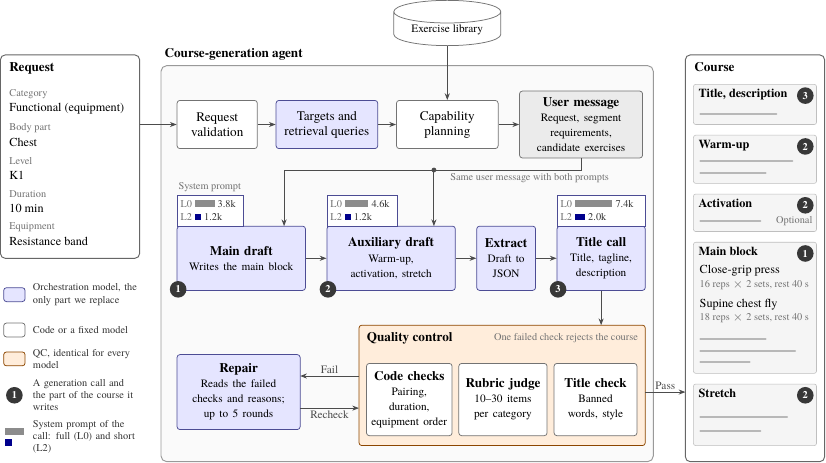}
\caption{\textbf{The course-generation agent.} Shaded boxes are steps run by the orchestration model, the only component replaced in our comparisons; white boxes are code or a fixed model, and QC is the same for every model. The numbered badges link each of the three generation calls to the part of the course it writes, and the tab on each call gives the length of its system prompt, full (L0) and short (L2, Section~\ref{sec:tiers}). The request and the two main-block rows are those of case B.3 (Appendix~\ref{app:cases}).}
\label{fig:agent}
\end{figure}

The course-generation agent is where a design becomes a course, and where we measure whether the expertise is in the model. It takes a structured request (category, target body part, difficulty level, duration, equipment) and returns a complete course: a warm-up, an optional activation block, a main block, and a stretch, each exercise with sets, repetitions or duration, and rest, plus a title, tagline, and description. The agent works in steps (Figure~\ref{fig:agent}). One language model, the \emph{orchestration model}, plans the course, drafts it, and repairs it when QC rejects it. This is the role \vfive{} fills, and the only part of the agent we replace when we compare models.

Before anything is drafted, code recalls candidate exercises from the production exercise library, from which every exercise of a course must come, and writes the requirements for each block (the \emph{segment requirements}). The orchestration model then makes three \emph{generation calls}, each with its own system prompt. The \emph{main draft} writes the main block from the request, the segment requirements, and the candidate exercises. The \emph{auxiliary draft} writes the warm-up, activation, and stretch around the finished main block. The \emph{title call} writes the title, tagline, and description. In production these three system prompts are where the guidelines reach the model, so they are the prompts this report shortens (Section~\ref{sec:tiers}).

QC checks the course in three parts: hard constraints in code, a per-category rubric judged by an LLM, and a check of the title. One failed check rejects the course, which returns to the orchestration model with the QC feedback for up to five repair rounds.

\subsection{Domain expertise and how the prompt carries it}
\label{sec:tiers}

\paragraph{The handbook.}
What separates a usable course from a list of exercises is domain expertise, and Keep's coaches and course editors maintain it in written form as a handbook (Table~\ref{tab:expertise}). QC enforces the same handbook, with a rubric of 10 to 30 items for each course category. Throughout this report, \emph{domain expertise} means this body of knowledge, a \emph{guideline} is one written statement of it, and a model's expertise is measured by whether its drafts satisfy the guidelines as QC enforces them. It is the expertise of designing one workout, not the whole of sports-and-health expertise.

The first four families of Table~\ref{tab:expertise} are coaching, and they govern what the two drafting calls write. The last is house style and governs what the title call writes. House style is content that varies between products, so by the rule of Section~\ref{sec:intro} it belongs in the prompt and not in the model. The handbook and QC include it all the same, so we keep it in scope and report it apart from the coaching guidelines (Section~\ref{sec:results-deletion}).

\begin{table}[!htb]
\caption{Families of domain expertise in the handbook, with examples from the guidelines and QC checks that appear in this report.}
\label{tab:expertise}
\centering
\small
\begin{tabularx}{\textwidth}{L{0.21\textwidth}Y}
\toprule
Family & Examples \\
\midrule
Session structure & Warm-up, optional activation, main block, and stretch, each with the exercise types it admits; total duration and the number of exercises in each block; no exercise repeated \\
Dosing and load & Sets, repetitions or duration matched to the user's level; rest intervals by exercise type and level (for an entry-level course, at least 20 seconds after a bilateral exercise) \\
Sequencing & Body positions kept continuous, without needless switches between standing, kneeling, and lying; no consecutive high-impact exercises; an intensity rhythm across the main block \\
Preparation and recovery & A warm-up specific to the joints and muscles of the main block; a stretch that covers every muscle group the main block trained \\
Presentation (house style) & Title, tagline, and description in house style, including a list of words a title must not contain \\
\bottomrule
\end{tabularx}
\end{table}

\paragraph{The full prompt and the short prompt.}
In production the orchestration model receives this expertise through the system prompts of the three generation calls: about 15,800 characters, of which about 6,100 are coaching guidelines in the two drafting prompts and about 5,400 are house style in the title prompt. This is the \emph{full prompt}, L0. The \emph{short prompt}, L2, is made from it by deleting whole paragraphs and individual guidelines; nothing is rewritten (Table~\ref{tab:tiers}). It keeps what decides whether the output can be parsed, the task statement and the output format, and removes the guidelines, which the model is now to supply. The short prompt is 73\% shorter, and one drafting prompt serves all seven course categories, where the full drafting prompt varies with the category. The list of words a title must not contain, which is house style, is deleted with the guidelines, and \vfive{} is trained to avoid these words without the list. Only the system prompt changes: the user message, which carries the request, the segment requirements, and the candidate exercise table (18,500--19,700 characters over the three calls), is the same for both prompts. The names L0 and L2 come from the pilot study of Appendix~\ref{app:pilot}, which also had an intermediate L1.

\vfive{} is trained to draft from the short prompt (Section~\ref{sec:stage4}), and the short prompt is its release configuration for the three generation calls. It is used nowhere else: repair rounds, the title fallback of the agent, and every other product use full prompts. \vone{} and the general-purpose models were built for the full prompt, so the main comparison runs every model on it, and the short prompt is the second test. Every agent result in this report names the prompt it was run on.

\begin{table}[!htb]
\caption{The two prompts of the course-generation agent: what each keeps, and the length in characters of the system prompts of the three generation calls of one course.}
\label{tab:tiers}
\centering
\small
\begin{tabularx}{\textwidth}{L{0.10\textwidth}YYrrrr}
\toprule
Prompt & Kept in the drafting prompts & Kept in the title prompt & \texttt{main} & \texttt{aux} & \texttt{title} & Total \\
\midrule
Full (L0) & Full production prompt & Full production prompt & 3,824 & 4,619 & 7,362 & 15,805 \\
Short (L2) & Task statement and output-format skeleton & Output method and 5 structural constraints & 1,166 & 1,153 & 1,979 & 4,298 \\
\bottomrule
\end{tabularx}
\end{table}

\subsection{Evaluation}
\label{sec:eval}

\vone{} was evaluated on rubrics for the three core capabilities alone. We keep those rubrics and add an evaluation inside the production agent and a test of what a prompt can still change. Offline, we also track instruction following, persona, and general capability.

\paragraph{In the agent.}
\label{sec:eval-agent}
A workout is designed inside the course-generation agent, so that is where we evaluate the design; the offline workout-plan rubric is near its ceiling for the strongest models. We replace only the orchestration model and hold the rest of the agent fixed: the exercise library, request validation, and QC, whose LLM judge is \vone{}, as in production. The requests are 160 de-duplicated real production requests from one week, in the seven course categories the agent serves. We call this set \textbf{Course-Gen-Hard}.

An LLM judge can favor text that it wrote itself \citep{panickssery2024}, and the QC judge is \vone{}, one of the models under comparison. We therefore check it against coaches on drafts it did not write. Two coaches judged 280 first drafts, 40 Course-Gen-Hard requests for each of seven models (\vone{}, \vfive{}, and five general-purpose models, all on the full prompt), against the same rubric, without seeing the model or the QC verdict, and settled their differences by discussion. QC agreed with them on 91.4\% of the drafts: 92.5\% on those of \vone{} and 90.5\% on those of the five general-purpose models. It agrees with coaches on other models' drafts as often as on its own.

The primary metric is the \emph{first-pass rate}: the share of requests whose first draft passes every QC check with no repair, which is the share of first drafts that production would accept as they are. We also report the \emph{final pass rate} after up to five repair rounds, but repair feeds the QC feedback back to the model and so hides most differences between models. For each run we also record the first-draft pass rate of each of the three calls, the number of repair rounds, and the input tokens per course.

Every model is first run on the full prompt, so that the main comparison holds the prompt fixed. The models that carry the argument are run again on the short prompt: \vfive{}, \vone{}, the strongest general-purpose model, and the earlier stages and Stage-4b variants of the recipe, among them a model that never saw a short prompt in training. A model's \emph{prompt dependence} is its first-pass rate on the full prompt minus its first-pass rate on the short prompt, in points. A model that has its expertise only from the prompt has a large prompt dependence. A value near zero can mean two things: the model holds the expertise itself, or it has only adapted to the short prompt. To tell them apart we use the model that never trained on a short prompt, and we always report prompt dependence next to the two rates. We also report the drop call by call, since the drafting calls carry the coaching guidelines and the title call the house style (Section~\ref{sec:tiers}).

\vfive{} was run three times on each prompt and \vone{} four times on the full prompt; for them we report the mean over the runs, and Table~\ref{tab:hard} gives the range. Every other model, stage, and variant was run once. Where we give an interval for the difference between two models, it is a 95\% confidence interval from a paired bootstrap over the 160 requests, in which each request contributes its pass rate over the runs of a model. The pilot study in Appendix~\ref{app:pilot} compares single runs and uses the exact McNemar test \citep{mcnemar1947}. One function builds the system prompt of a call for both the training-data builder and the agent, so the prompts used in training and in serving are byte-identical, and we verify from the trace which prompt each call received. No training request is an evaluation request. Repair rounds and the title fallback, a one-shot prompt for a title that has failed QC, stay on the full prompt for every model, because they were not part of training.

\paragraph{Revised guidelines.}
The model is trained to hold the guidelines, so we also test that a prompt can still change them. Some guidelines are preferences, such as a rest length, which a product may want otherwise; others are principles that hold for any coach. Four revisions of a trained guideline, three of a preference and one against a principle, are each run on 40 requests: one sentence stating the revised guideline is appended to the short system prompt, and code checks whether the first draft follows it. Appendix~\ref{app:protocols} gives the protocol.

\paragraph{Offline.}
\label{sec:eval-biz}
For the core capabilities we reuse the \vone{} rubric framework without change \citep{keepace_v1_2026}: for each task, 100 held-out Chinese prompts are scored against binary, expert-designed rubrics by an LLM judge, Claude Sonnet 4.6 \citep{claudesonnet46_2026}, and the task score is the percentage of applicable rubric items passed. Fifteen models are compared on the same prompts and rubrics. Eight of them, \vone{} and seven baselines, were scored for the \vone{} report in April 2026 and the others in October 2026, in a different serving environment; Qwen3.8-27B was scored in both, and its three task scores differ by at most 0.7 points. Local models run in non-thinking mode; API models that cannot disable reasoning run at their lowest reasoning setting.

\label{sec:eval-if}
Instruction following is measured on IFEval \citep{ifeval2023} and on the IFBench test set \citep{ifbench2025}, 300 prompts whose constraint types are disjoint from our training constraints. Both are scored at the prompt level, where a prompt counts only if every one of its constraints is met, and in non-thinking mode. Persona consistency is measured on 82 questions about the model's identity, developer, and tone, including adversarial phrasings. Handbook QA is a set of 60 held-out questions that apply the guidelines to a case (Section~\ref{sec:data-course}). General capability is tracked with C-Eval \citep{ceval2023}, 110 held-out mathematics problems, BFCL v3 for tool calling \citep{bfcl2025}, and $\tau^3$-bench, the current version of the $\tau$-bench family, for multi-turn agents \citep{taubench2024,tau2bench2025}. Checkpoints within a stage were chosen on these offline scores; the agent evaluation was never used to choose one.

\section{Repair: instruction following before any domain data}
\label{sec:repair}

Instruction following is what the last step depends on: once the expertise is in the model, the prompt holds only what must be followed as written, and it must still be able to change a preference that was trained in. Section~\ref{sec:intro} gave the reason it cannot be left to chance: domain training wears it away. \vone{} ended below its base, and in its ablation supervised fine-tuning alone took IFBench from 45.33 to 31.67 \citep{keepace_v1_2026}. The new base, strengthened for thinking, coding, and agentic work, paid the same price, and the \vone{} recipe applied to it lowers the scores again (Figure~\ref{fig:headline}, middle). This section \emph{repairs} instruction following before any domain data is used. It first finds what was lost (Section~\ref{sec:diagnosis}), then lets the model's thinking mode teach its direct mode (Stage~1, Section~\ref{sec:stage1}), and then extends the gain by reinforcement learning (Stage~2, Section~\ref{sec:stage2}). Every later stage \emph{guards} it.

\subsection{Diagnosis: the ability is there, but direct answers do not use it}
\label{sec:diagnosis}

We first asked whether Qwen3.8-27B had lost the ability to follow instructions or had only stopped using it when it answers directly, in the non-thinking mode. We assembled a diagnostic set of 1,015 prompts (575 Chinese, 440 English) carrying 3,229 constraints that a program can check, drawn from IFEval-style prompts, rule-verified multi-constraint prompts \citep{recast2025,raif2025}, prompts with executable checkers, and the IFBench training constraints \citep{ifbench2025}. The set is used only for diagnosis and is excluded from all training data. Both bases were run with and without thinking, three samples per prompt; a prompt passes only if all its constraints are satisfied.

\begin{table}[!htb]
\caption{Prompt-level pass rate (\%) on the diagnostic set, averaged over three samples.}
\label{tab:diagnosis}
\centering
\small
\begin{tabular}{lccc}
\toprule
Configuration & All & Chinese & English \\
\midrule
Qwen3.8-27B, thinking & \textbf{60.5} & \textbf{72.9} & \textbf{47.6} \\
Qwen3.5-27B, thinking & 51.7 & 64.0 & 39.0 \\
Qwen3.5-27B, non-thinking & 41.6 & 60.4 & 22.1 \\
Qwen3.8-27B, non-thinking & 36.1 & 54.0 & 17.5 \\
\bottomrule
\end{tabular}
\end{table}

The new base is the strongest of the four configurations when it thinks and the weakest when it does not (Table~\ref{tab:diagnosis}), the pattern one would expect of a model strengthened for thinking. Its thinking mode beats its own non-thinking mode by 24.4 points. The gap is largest where an answer must be counted or tracked while it is written, and it widens with the number of constraints: on English prompts with more than ten constraints, the thinking mode passes 48.7\% and the non-thinking mode 4.7\% (Appendix~\ref{app:config}). So the ability is not lost; the model does not use it when it answers directly. And because the ability is in the same weights, the most direct teacher for the non-thinking mode is the model's own thinking mode.

\subsection{Stage 1: the thinking mode teaches the direct mode}
\label{sec:stage1}

Stage~1 is supervised fine-tuning (SFT) with LoRA \citep{lora2022}: the non-thinking mode is trained on answers that the model's own thinking mode wrote and a checker verified, a distillation of slower reasoning into direct answers \citep{system2distill2024}. We collected 8,000 prompts with constraints that a program can check, half Chinese and half English, from IFEval-style prompts \citep{raif2025}, the IFBench training constraints \citep{ifbench2025}, and a multi-constraint collection that ships executable checking code. %

The teacher is Qwen3.8-27B in thinking mode at low reasoning effort, answering each prompt four times; a prompt on which all four answers fail is answered twice more at the highest effort. We did not use the highest effort throughout: it passed more often (72.2\% against 67.5\% per sample), but partly by gaming the checkers, for example by padding with repeated letters to hit a letter count, and such answers make poor targets. Of 36,358 teacher answers, 21,907 satisfied every constraint and passed our filters for truncation, reasoning leakage, repetition, and language mismatch. For each prompt we kept the passing answer of median length, removed the reasoning, and stored the final answer as a non-thinking target. This yields 6,452 examples (81\% of prompts). We also kept 625 examples in thinking format so that the thinking mode stays usable. All instruction-following data, here and in Stage~2, is deduplicated against the diagnostic set, IFEval, and the IFBench test set (Appendix~\ref{app:config}).

The other half of the Stage-1 data (50.8\%) has one job, to hold earlier abilities in place: answers to general prompts, sampled from the non-thinking mode itself and filtered for correctness. Where this data comes from matters. A first version took it from the thinking teacher, whose final answers are much shorter than what the non-thinking mode writes (a median of 1,287 characters on mathematics problems against 2,809); the student learned to skip derivations, and accuracy on a held-out mathematics set fell from 70.0\% to 49.1\%. With the model's own non-thinking answers it stays at 69.1\%, and the instruction-following gain is unchanged. This is the first use of a rule the later stages keep: the data that preserves an ability comes from the model being trained.

Stage~1 raises IFEval from 80.59 to 85.03, but IFBench only from 35.67 to 36.67. IFBench uses constraint types absent from the training data: supervised distillation teaches the constraint types it has seen and little else.

\subsection{Stage 2: reinforcement learning on the number of constraints satisfied}
\label{sec:stage2}

Stage~1 left the constraint types it had not seen where they were. Stage~2 goes after them with reinforcement learning, group relative policy optimization (GRPO) \citep{grpo2024}, on prompts with several checkable constraints. The model is rewarded for the constraints it satisfies and not for matching a target answer, and reinforcement learning of this kind has been observed to carry over to unseen constraint types better than supervised training \citep{ifbench2025}.

A separate pool of 9,992 candidate prompts was filtered by difficulty. The Stage-1 model answered each prompt four times at temperature 1.0, and we dropped 3,956 prompts that it passed every time, since a group with identical rewards gives no gradient, 450 that it never satisfied, which usually indicates a faulty prompt or checker, and 13 that exceeded the length limit. The remaining 5,573 prompts form the training set. For a prompt with $K$ constraints of which the answer $y$ satisfies $k$, the reward is
\begin{equation}
r(y) = \frac{k}{K} + 0.5 \cdot \mathbb{1}[k = K],
\end{equation}
and it is set to zero for empty answers, leaked reasoning, and degenerate repetition, which blocks the padding exploits seen in Stage~1. Each step samples eight answers for each of 16 prompts and normalizes rewards within each group.

After 100 steps IFEval is at 89.46 and IFBench at 46.67, from 85.03 and 36.67. Stage~1 brought back the constraint types the model had trained on, and Stage~2 the ones it had not; together they put instruction following slightly above the previous-generation base (87.99 and 45.33). Two choices mattered. The learning rate must suit LoRA: at $5\times10^{-6}$ the model barely moved (IFBench 38.0), and $2\times10^{-5}$ gave the gains above. And training has to stop early: a further 100 steps add nothing on either benchmark and lower the data-analysis score.

The two stages hardly move the core-capability mean, which is 85.94 for the base, 87.26 after Stage~1, and 87.29 after Stage~2, so the repair is not a hidden form of domain training. Stage~3 starts from a model whose instruction following has been repaired before any domain data is used.

\section{Strengthen: the core capabilities, with instruction following guarded}
\label{sec:align}

Stage~3 strengthens the three core capabilities and adds the Keepace.ai persona. These capabilities are what the model is for, and this is the step at which \vone{} lost its instruction following. The repaired model would lose it in the same way: trained on the core-capability data as it stood, with neither of the two data measures below, its IFBench falls from 46.67 to 36.33 after eight epochs (Table~\ref{tab:objective}), almost back to where the repair began. Three choices keep it. Two are in the data (Section~\ref{sec:data-biz}): every training answer is checked against its own system prompt, and the set carries a small share of instruction-following pairs sampled from the model itself. The third is the objective (Section~\ref{sec:stage3}): the data is trained in by preference optimization with a likelihood term, \dpop{}, and not by supervised fine-tuning.

\subsection{Data: a compliance check and on-policy pairs}
\label{sec:data-biz}

The core-capability data are the 3,311 preference pairs of \vone{}, each a prompt with a chosen and a rejected answer. They cover workout plans (852), data analysis (808), identity and company facts (752), knowledge QA (728), and prompts without a system message (171), and they were built before any check on system prompts existed. We add a \emph{compliance check}: the chosen answer of every pair must satisfy the hard requirements its own system prompt states, such as a length limit, a required structure, or a required form of reply. The check flags 206 data-analysis pairs: in 23 the chosen answer exceeds a 150-character limit, in 115 it lacks a required three-part structure, and in 68 it does not give the guided, question-led reply the prompt asks for. Left in, such pairs would reward the very behavior that Stages~1 and~2 removed. We rewrote 204 of the 206 into answers that keep the content and satisfy the requirement, and paired each rewrite as chosen with the original as rejected. The two differ almost only in compliance, which makes these pairs a clean signal for following the system prompt. The other 3,105 pairs pass unchanged.

To hold instruction following in place while this data is trained in, we add 650 preference pairs sampled from the Stage-2 model itself (\emph{on-policy} pairs), half Chinese and half English. This is the rule of Stage~1 again: the data that preserves an ability comes from the model being trained. The chosen answer passes every constraint of its prompt. The rejected answer has a constraint-satisfaction rate at least 0.25 lower and a similar length, so that the pairs do not teach a length preference. A further 51 pairs, also sampled from the Stage-2 model, put a length limit in the system prompt of a data-analysis input. The final set has 4,010 pairs, of which the on-policy pairs are 16.2\% (Table~\ref{tab:data}).

\subsection{Stage 3: preference optimization with a likelihood term}
\label{sec:stage3}

Stage~3 keeps the \vone{} objective \citep{keepace_v1_2026}: full-parameter direct preference optimization (DPO) \citep{dpo2023} with an auxiliary likelihood term on the chosen answer \citep{orpo2024},
\begin{equation}
\mathcal{L} = -\log \sigma\!\left(\beta\left[\log\frac{\pi_\theta(y_w \mid x)}{\pi_{\text{ref}}(y_w \mid x)} - \log\frac{\pi_\theta(y_l \mid x)}{\pi_{\text{ref}}(y_l \mid x)}\right]\right) - \alpha \log \pi_\theta(y_w \mid x),
\end{equation}
with $\beta = 0.1$ and $\alpha = 0.7$, where $y_w$ and $y_l$ are the chosen and rejected answers and $\pi_{\text{ref}}$ is the frozen starting model. The first term teaches the model to prefer the chosen answer to the rejected one; the second raises the likelihood of the chosen answer itself. We write \dpop{} for this objective from here on, and DPO for its first term alone.

What changes from \vone{} is the starting point, which is the Stage-2 model and not the base, and the data of Section~\ref{sec:data-biz}. After eight epochs the core-capability mean is at 91.77, from 87.29, and the persona score at 86.6, from 61.0. Instruction following does not fall: IFEval and IFBench end at 90.20 and 49.00, above the 89.46 and 46.67 at which the stage began. Table~\ref{tab:objective} compares the alternatives we ran; three findings follow from it.
\phantomsection\label{sec:abl-objective}

\begin{table}[!htb]
\caption{Ways of training in the core-capability data, all starting from the Stage-2 model. ``IF pairs'' is the share of on-policy instruction-following pairs in the training set; the supervised variant carries 20\% instruction-following replay in their place.}
\label{tab:objective}
\centering
\small
\begin{tabularx}{\textwidth}{Yccccc}
\toprule
Variant & IF pairs & IFEval & IFBench & Core mean & Persona \\
\midrule
Stage-2 model (starting point) & --- & 89.46 & 46.67 & 87.29 & 61.0 \\
\midrule
LoRA, DPO, 4 epochs & 29\% & 89.46 & \textbf{51.00} & 86.93 & 74.4 \\
LoRA, SFT on the chosen answers, 2 epochs & replay & 85.95 & 40.33 & 91.86 & 74.4 \\
Full, \dpop{}, 4 epochs & 29\% & 90.02 & 50.67 & 88.28 & 82.9 \\
Full, \dpop{}, 8 epochs, unchecked data & 0\% & 88.17 & 36.33 & \textbf{92.91} & \textbf{87.8} \\
\textbf{Full, \dpop{}, 8 epochs, checked data} (Stage 3) & 16\% & \textbf{90.20} & 49.00 & 91.77 & 86.6 \\
\bottomrule
\end{tabularx}
\end{table}

\emph{The objective decides whether the capability is learned.} LoRA DPO left the core-capability mean where it started, at any learning rate we tried: the model learned to tell chosen from rejected without learning to write the chosen answer. Supervised fine-tuning on the same chosen answers, with the same adapter, raised the mean to 91.86, so the adapter's capacity was not the limit. What plain DPO lacks is the likelihood term, which teaches the model to write the chosen answer. With it, full-parameter \dpop{} reaches the same level, but only when trained long enough: 88.28 after four epochs and 91.77 after eight.

\emph{Supervised fine-tuning costs instruction following even with replay; preference optimization with on-policy pairs does not.} The supervised variant lost 3.5 points of IFEval and 6.3 of IFBench with 20\% instruction-following replay in its data, in line with the \vone{} ablation. The DPO and \dpop{} variants that include instruction-following pairs lost nothing.

\emph{A small share of on-policy pairs on checked data holds instruction following.} With neither measure, eight epochs of \dpop{} take IFBench from 46.67 to 36.33. With 29\% of on-policy pairs IFBench rose by 4 points, more signal than needed, so we halved the share. At 16\%, eight epochs leave IFBench at 49.00 while the core-capability mean reaches 91.77, about one point below the variant with neither measure.

\paragraph{What Stage 3 hands on.}
\label{sec:align-handoff}
The second lesson of \vone{} is answered at this point: its core-capability data is trained in, and instruction following ends the stage higher than it began, where \vone{} ended below its base. The core-capability mean is not yet above that of \vone{} (92.88); the rest of the gain arrives when the same pairs are replayed in Stage~4a. What the model does not yet have is the domain expertise. It still needs a prompt to tell it how a workout is built: in the agent its first drafts pass QC no more often than those of \vone{} on the full prompt (60.6\% against 63.6\%), and with the guidelines deleted they pass 15.6\%. Following the prompt better does not by itself make a better design.

\section{Internalize: domain expertise from the prompt into the model}
\label{sec:internalize}

This is the main step of the release. After Stage~3 the domain expertise of Section~\ref{sec:tiers} is still something a prompt has to tell the model: it answers 11.7\% of held-out questions about the guidelines, and its drafts depend on the prompt as much as those of \vone{} (Section~\ref{sec:align-handoff}).

Holding expertise in the model means three things, and Stage~4 teaches them with three kinds of data (Table~\ref{tab:learned}). The model has to \emph{know} the guidelines: Stage~4a trains it with \dpop{} on questions that ask it to apply the handbook to concrete cases. It has to \emph{use} them while it writes, which knowing does not ensure: Stage~4b is on-policy self-distillation (OPSD) with privileged information, in which the teacher is the same model reading the guidelines. And it has to use them \emph{when the prompt does not state them}, without losing the use of a prompt that does: part of the Stage-4b data is real calls of the course-generation agent, in which the student reads the short prompt or the full prompt.

\begin{table}[!htb]
\caption{What Stage~4 teaches, with what data, and where each part shows. First-pass rates are on Course-Gen-Hard.}
\label{tab:learned}
\centering
\small
\begin{tabularx}{\textwidth}{L{0.2\textwidth}YL{0.34\textwidth}}
\toprule
What is learned & Data & Where it shows \\
\midrule
To know the guidelines & Stage~4a: 1,431 preference pairs on handbook questions, each rejected answer wrong in one guideline point, mixed with Stage-3 replay & Handbook QA from 11.7\% to 28.3\%; first pass with the short prompt from 15.6\% to 33.1\%, and with the full prompt almost unchanged (60.6\% to 63.1\%) \\
To use them in a draft & Stage~4b: 1,431 handbook-QA rows whose teacher reads the guidelines, with 1,160 anchor rows & First pass with the full prompt from 63.1\% to 75.0\% \\
To use them when the prompt is silent, and still follow a prompt that states them & Stage~4b: 970 pipeline rows; the student reads the short or the full prompt, the teacher the full prompt and a QC-passed draft & First pass with the short prompt from 41.9\% to 74.2\%, with the full prompt at 76.5\% \\
\bottomrule
\end{tabularx}
\end{table}

Two parts of this step are new in this release: the handbook questions, which both train the expertise and test whether it was learned, and self-distillation with privileged information. The section first states the constraint the design works under (Section~\ref{sec:constraint}), then describes Stage~4a (Section~\ref{sec:data-course}) and Stage~4b (Section~\ref{sec:stage4}), and ends with the controls that separate what each part brings (Section~\ref{sec:abl-rules}).

\subsection{The constraint: the full prompt must keep working}
\label{sec:constraint}

The short prompt is used in one place, the three generation calls of the agent. Everywhere else the model is still configured by a long and explicit system prompt: in every other product, and in the repair rounds and fallbacks of the agent itself. The handbook is also revised from time to time (51 of our handbook questions were retired because their guidelines had changed), and a revised handbook can be supplied in full only if the full prompt still works. A model that had learned to ignore a handbook in its prompt, or to depend on its absence, would fail in all of those places. The full prompt must therefore keep working.

\phantomsection\label{sec:pilot}
A pilot study on \vone{}, on 140 requests (Appendix~\ref{app:pilot}), showed both that the plan works and that this risk is real. Deleting the guidelines without training broke the model, and self-distillation on short prompts restored it: the first-pass rate was 53.6\% with the full prompt, 8.6\% with the short one, and 54.3\% with the short one after training. Training on an intermediate prompt first moved nothing (38.6\% to 39.3\%), so we use none. But the model trained on short prompts alone fell from 54.3\% to 21.4\% when the full prompt was supplied again. Stage~4b therefore trains on both prompts together.

\subsection{Stage 4a: preference pairs that differ in one guideline point}
\label{sec:data-course}

The handbook is first turned into questions. We built 1,592 of them, each asking the model to apply guidelines to a concrete case and not to recite them: judging whether an arrangement passes a check, applying a threshold, handling an exception, auditing a full course, or repairing a failed draft. Sixty are held out as the handbook-QA test set.

The training data are preference pairs. The chosen answer is the reference answer, and the rejected answer is a counterexample written by hand that changes one guideline point of it, such as a wrong verdict (460 pairs), a missed exception (290), or a wrong threshold (279). The two answers share most of their text (median similarity 0.77--0.91 across batches), so what a pair teaches is the guideline point and little else. After removing the held-out questions and their near-duplicates, the 51 whose guidelines had since been revised, 7 whose reference answer contradicted the guidelines, and 14 that were over-length, 1,431 pairs remain. They are mixed with 2,862 pairs replayed from the Stage-3 set, two for each new pair, to hold the core capabilities and instruction following in place.

Stage~4a continues full-parameter \dpop{} from the Stage-3 model for one epoch, with the Stage-3 hyperparameters. It has two effects. Accuracy on the held-out handbook questions rises from 11.7\% to 28.3\%. And the core-capability mean rises from 91.77 to 93.94, above \vone{} (92.88): the replayed pairs continue the Stage-3 training, which had not levelled off. Instruction following gives some ground in this stage, with IFBench going from 49.00 to 43.67 (Section~\ref{sec:results-if}).

In the agent, the first-pass rate with the guidelines deleted doubles, from 15.6\% to 33.1\%, and is still half the rate with the full prompt (63.1\%). Answering more handbook questions has moved the drafts only part of the way.

\subsection{Stage 4b: on-policy self-distillation with privileged information}
\label{sec:stage4}

\begin{figure}[t]
\centering
\includegraphics[width=\textwidth]{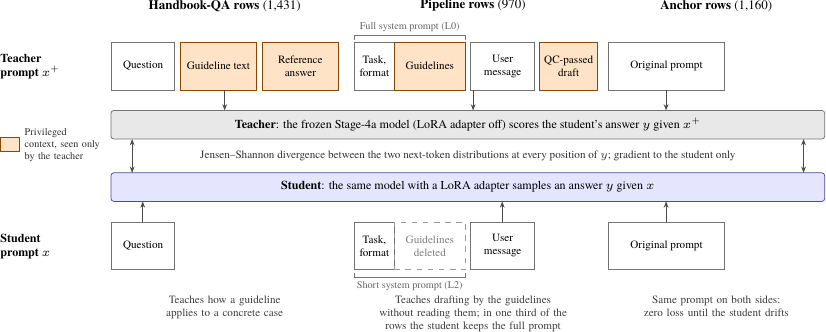}
\caption{\textbf{Stage 4b: on-policy self-distillation with privileged information.} Teacher and student are the same model: the student carries the LoRA adapter being trained, and the teacher is the frozen Stage-4a model. The student writes an answer from its own prompt, and the loss moves its next-token distribution toward the teacher's at every position of that answer (Equation~\ref{eq:opsd}). The three kinds of row differ only in what the teacher prompt adds (shaded). In a pipeline row the addition is the guidelines that the short prompt leaves out and a draft that passed QC; in one third of these rows the student keeps the full prompt and only the draft is privileged. Anchor rows add nothing and hold the other abilities in place. Block widths are not to scale.}
\label{fig:opsd}
\end{figure}

Stage~4b closes the gap between knowing a guideline and using it while writing a course. The method is on-policy self-distillation \citep{gkd2024,opsd2026} with privileged information, in the spirit of learning using privileged information \citep{lupi2009} and its unification with distillation \citep{lopezpaz2016}: the teacher is the model itself, reading something the student does not. Each training row pairs a student prompt $x$ with a teacher prompt $x^{+}$ that holds the same request and some privileged context (Figure~\ref{fig:opsd}). The student writes an answer $y$ from its own prompt, which is what on-policy means. At every position of that answer the teacher, reading $x^{+}$, gives its distribution over the next token, and the loss moves the student's distribution toward it:
\begin{equation}
\mathcal{L}_{\text{OPSD}} = \mathbb{E}_{y \sim \pi_\theta(\cdot \mid x)}\left[\frac{1}{|y|}\sum_{t=1}^{|y|} \mathrm{JSD}_{\beta}\!\left(\pi_{\theta_0}(\cdot \mid x^{+},\, y_{<t}) \,\Vert\, \pi_\theta(\cdot \mid x,\, y_{<t})\right)\right],
\label{eq:opsd}
\end{equation}
where $\pi_{\theta_0}$ is the frozen Stage-4a model, $\pi_\theta$ is the same model with the LoRA adapter being trained, no gradient flows through the sampling of $y$, and $\mathrm{JSD}_\beta$ is the Jensen--Shannon divergence with weight $\beta = 0.5$.

Two properties of this objective matter. The student is corrected on its own drafts: the teacher never shows a complete reference answer, and only says, at each position of what the student wrote, what a model that had read the guidelines would write next. And there is no likelihood term on any reference text, so supervision reaches the student only through the teacher's distribution. A variant that trained directly on rewritten reference answers spread their style to unrelated tasks (Section~\ref{sec:abl-failed}).

\paragraph{Three kinds of row.}
The rows differ only in what the teacher prompt adds. In the 1,431 \emph{handbook-QA rows} it adds the text of the relevant guidelines and a reference answer to the question; these rows teach how a guideline applies to a case. In the 970 \emph{pipeline rows}, described next, it adds the guidelines of the full prompt and a QC-passed draft; these teach the model to draft by the guidelines without reading them. In the 1,160 \emph{anchor rows}, drawn from core-capability, persona, instruction-following, and general prompts, it adds nothing. The teacher of an anchor row differs from the student only by the adapter, so the loss is zero at the start and grows only as the student drifts on that task. Anchor rows thus hold the other abilities in place with no stored reference answers. This is the rule of Stages~1 and~3 in its plainest form: what the student is held to is the model's own behavior.

\paragraph{Pipeline rows.}
A pipeline row is one of the three generation calls of the agent, taken from a production run. The rows come from 380 de-duplicated production requests, collected in a different period from the evaluation requests and disjoint from them. Of these, 330 yielded a course that passed QC (285 on the first draft and 45 after repair). Their calls give 970 rows, a few short of three per course, because a draft that passed only after repair is kept only when it still answers the original call. A request is a short combination of fields (category, body part, level, duration, equipment), so we also check overlap on that combination: 63 of the 160 Course-Gen-Hard requests share theirs with a training request, and Section~\ref{sec:results-deletion} reports the other 97 separately.

The student prompt is the system prompt of the call followed by the user message; the system prompt is the short one in two thirds of the rows and the full one in the rest. A short-prompt row is, byte for byte, an input the released model receives in production. The teacher prompt is the same call with the full system prompt, followed by a QC-passed reference draft for that call and an instruction to complete the task independently without copying it. The reference drafts come from a first Stage-4b model, trained on the handbook-QA and anchor rows alone and run in the agent with the full prompt (the variant without pipeline rows in Section~\ref{sec:abl-rules}).

Two choices need a reason. The teacher sees a reference draft because the full prompt alone would make a weak teacher: with the handbook in view, the frozen Stage-4a model passes QC on 63.1\% of first drafts, and a student distilled from it could at best match it. The draft turns the teacher into a model that has read the guidelines and seen one arrangement that satisfies them. The price is that part of what the student learns is imitation of one draft and not application of the guidelines. And one third of the rows keep the full prompt for the student, so that only the draft is privileged, because the full prompt must keep working (Section~\ref{sec:constraint}).

\paragraph{Outcome.}
We train a LoRA adapter for two epochs and merge it. The result is \vfive{}. The gain is in the agent: the first-pass rate goes from 63.1\% after Stage~4a to 76.5\% with the full prompt, and from 33.1\% to 74.2\% with the guidelines deleted, so the prompt dependence falls from 30 points to about 2. The offline scores hardly move: the core-capability mean goes from 93.94 to 94.22 and IFBench from 43.67 to 44.00, and persona returns from 90.2 to its Stage-3 level (86.6).

\paragraph{When privileged information helps.}
\label{sec:why}
To see what the teacher passes on, we sampled 300 training questions and compared answers under different views of the privileged context. The student answered 24\% correctly, the teacher with the guidelines alone 69\%, and the teacher with a reference answer 99--100\%. For fact, boundary, audit, and application questions the guidelines suffice (77--100\%), so what the teacher passes on is how to apply a guideline. For repair and diagnosis questions the teacher fails even with the guidelines in view (35\% and 47\%) and succeeds only by reading the reference answer. There the student can only imitate an answer, and held-out questions of those types remain almost entirely wrong after training. Distillation with privileged information works when the privileged context is enough to derive the answer.

The handbook-QA score stays low: the released model answers 26.7\% of the held-out questions, and the best variant one in three. Yet with the guidelines deleted its first drafts pass QC 74.2\% of the time. What Stage~4 puts in the model shows in how it writes more than in what it can state when asked. That is why this report speaks of expertise and not of knowledge, and measures it in the agent.

\subsection{Controls: what each part brings}
\label{sec:abl-rules}

\paragraph{What each method brings.}
Table~\ref{tab:rules} compares the ways of adding handbook knowledge that we ran. OPSD alone gives the largest gain in handbook-QA accuracy, from 11.7\% to 33.3\% (13 items turned correct and none turned wrong). Two epochs of handbook-QA \dpop{} reach 28.3\%, three items fewer out of 60, so neither is clearly the better teacher of guidelines. Handbook-QA \dpop{} gives the larger workout-plan gain, but the replay-only control matches it (96.49 against 96.53) without any handbook-QA pair: most of that gain is the Stage-3 training continued, and not handbook knowledge. Folding the handbook-QA pairs into Stage~3 and retraining from the Stage-2 model reaches the same handbook-QA accuracy (28.3\%) and loses about 3 points of workout-plan score. The supervised variant on rewritten reference answers is the failure described in Section~\ref{sec:abl-failed}. We therefore run \dpop{} for one epoch, for the core-capability gain and some handbook knowledge, and then OPSD.

\begin{table}[!htb]
\caption{Ways of adding handbook knowledge. ``Plan'' is the workout-plan rubric score. Rows start from the Stage-3 model unless stated. The single-method rows use no pipeline rows and were run on an earlier version of the handbook-QA data (1,275 preference pairs; 2,843 OPSD rows), which is why the one-epoch row differs from Stage~4a in Table~\ref{tab:trajectory}; the last row is the released model.}
\label{tab:rules}
\centering
\small
\begin{tabularx}{\textwidth}{Yccccc}
\toprule
Variant & Handbook QA & Plan & Core mean & IFEval & IFBench \\
\midrule
Stage-3 model (starting point) & 11.7 & 93.68 & 91.77 & 90.20 & 49.00 \\
\midrule
OPSD only, 3 epochs & \textbf{33.3} & 94.97 & 92.58 & 88.54 & 45.67 \\
Handbook-QA \dpop{} with replay, 1 epoch & 20.0 & 96.53 & 93.73 & 90.02 & 46.67 \\
Handbook-QA \dpop{} with replay, 2 epochs & 28.3 & 96.09 & 93.08 & \textbf{90.76} & 43.33 \\
Replay only, 1 epoch (control) & 21.7 & 96.49 & 93.05 & 88.72 & 43.67 \\
Joint retraining from the Stage-2 model, 8 epochs & 28.3 & 93.44 & 91.56 & 89.65 & 46.33 \\
LoRA SFT on rewritten reference answers & --- & 80.51 & 82.72 & 91.31 & 42.00 \\
\textbf{\dpop{}, then OPSD} (Stages 4a and 4b) & 26.7 & \textbf{96.58} & \textbf{94.22} & 88.35 & 44.00 \\
\bottomrule
\end{tabularx}
\end{table}

\paragraph{What the pipeline rows contribute.}
Table~\ref{tab:pipeline-rows} varies only the pipeline rows of Stage~4b. All four models start from the Stage-4a model and share the handbook-QA and anchor rows. One has no pipeline rows; the other three use the same requests and reference drafts and differ only in the prompt the student reads.

\begin{table}[!htb]
\caption{Pipeline rows in Stage~4b: first-pass rate (\%) on Course-Gen-Hard with the full prompt (L0) and the short prompt (L2).}
\label{tab:pipeline-rows}
\centering
\small
\begin{tabular}{llcc}
\toprule
 & Student prompt in & \multicolumn{2}{c}{First pass, agent run with} \\
\cmidrule(lr){3-4}
Variant & pipeline rows & Full (L0) & Short (L2) \\
\midrule
No pipeline rows & --- & 75.0 & 41.9 \\
Pipeline rows, full prompt only & full & \textbf{78.1} & 46.3 \\
Pipeline rows, short prompt only & short & 51.3 & \textbf{75.6} \\
\textbf{Mixed} (\vfive{}) & full : short = 1 : 2 & 76.5 & 74.2 \\
\bottomrule
\end{tabular}
\end{table}

\emph{Part of the expertise shows up with no support from the prompt.} The model without pipeline rows has met the guidelines only as questions and answers and has never seen a short prompt. Given the short prompt, its first drafts pass QC for 41.9\% of requests, against 75.0\% with the full prompt; the Stage-4a model passes 33.1\%, and the Stage-3 model, which has had no training on the handbook at all, 15.6\%. This is our evidence that expertise is held in the model independently of the prompt, and it also shows that it is not held well enough to deploy. The 74.2\% of the released model answers a different question: that model was trained on short prompts, so its figure shows that the short prompt can be deployed.

\emph{Seeing agent data does not close the gap; training on the short prompt does.} The full-prompt-only variant distills QC-passed drafts of real requests but never sees a short prompt. With the short prompt it passes 46.3\%, 4 points above the model without pipeline rows, and with the full prompt 78.1\%, 3 points above it. The remaining 28 points to the 74.2\% of the released model come from training with the short prompt in the student's view, and not from seeing more course-generation data.

\emph{Training on short prompts alone specializes the model.} The short-prompt-only variant reaches 75.6\% with the short prompt, level with the released model, but passes only 51.3\% when the full prompt is restored, 25 points below the released model. This repeats, in milder form, what the pilot saw on \vone{}. Mixing the two prompts costs nothing with the short prompt and keeps the full prompt working.

\section{Results}
\label{sec:results}

This section reports the results in the order of the claims: the design is better (Section~\ref{sec:results-agent}), the expertise is in the model (Section~\ref{sec:results-deletion}), the model stays configurable (Section~\ref{sec:results-override}), and the core capabilities are stronger (Section~\ref{sec:results-biz}). Section~\ref{sec:results-if} then follows instruction following through the stages, and Section~\ref{sec:results-retention} checks general capability.

\subsection{The design is better: on the same prompt, more first drafts pass QC}
\label{sec:results-agent}

Given the full prompt, the first draft of \vfive{} passes QC for 76.5\% of Course-Gen-Hard requests (Table~\ref{tab:hard}). On the same prompt \vone{} passes 63.6\%, and the five general-purpose models between 63.1\% and 71.2\%. \vfive{} is 12.9 points above its predecessor, with a 95\% interval from 7.7 to~18.0. It is also above each of the five general-purpose models: for four of them the interval of the lead lies above zero, and for the strongest, Claude Opus 5.5, the lead is 5.3 points with an interval from $-2.2$ to~$+12.8$, which includes zero. A 27B model served in non-thinking mode thus surpasses its predecessor on this task and is level with the strongest general-purpose model. Final pass rates are close for all models on the full prompt (88--95\%), because the repair loop recovers most failed drafts.

\begin{table}[!htb]
\caption{Course-Gen-Hard: first-pass and final pass rates (\%) in the production course-generation agent on 160 real requests, with the full prompt and with the short prompt. $\Delta$ is the first-pass rate of \vfive{} on the same prompt minus that of the row, in points, with a 95\% confidence interval from a paired bootstrap over requests. The rates of \vfive{} are means of three runs, with first-pass rates of 74.4--78.1 with the full prompt and 72.5--76.3 with the short one; those of \vone{} on the full prompt are means of four runs (58.8--68.8). The other rows are single runs.}
\label{tab:hard}
\centering
\small
\begin{tabular}{lccl}
\toprule
Orchestration model & First pass & Final pass & $\Delta$ (95\% CI) \\
\midrule
\multicolumn{4}{l}{\emph{Full prompt (L0, 15.8k characters): every model is given the guidelines}} \\
\textbf{\vfive{}} & \textbf{76.5} & 95.0 & --- \\
\vone{} & 63.6 & 93.8 & $+12.9$ ($+7.7$, $+18.0$) \\
Claude Opus 5.5 & 71.2 & 89.4 & $+5.3$ ($-2.2$, $+12.8$) \\
GLM-5.3 & 66.9 & 92.5 & $+9.6$ ($+1.9$, $+17.3$) \\
GPT-6.1 & 66.2 & 88.1 & $+10.3$ ($+2.2$, $+18.4$) \\
DeepSeek V4.1 Flash & 65.6 & 93.1 & $+10.9$ ($+4.1$, $+18.0$) \\
Kimi K3.1 Pro & 63.1 & 94.4 & $+13.4$ ($+5.9$, $+20.9$) \\
\midrule
\multicolumn{4}{l}{\emph{Short prompt (L2, 4.3k characters): the guidelines are deleted}} \\
\vfive{} & 74.2 & 94.8 & --- \\
\vone{} & 12.5 & 86.3 & $+61.7$ ($+55.2$, $+67.7$) \\
Claude Opus 5.5 & 20.0 & 83.1 & $+54.2$ ($+47.1$, $+61.0$) \\
\bottomrule
\end{tabular}
\end{table}

\paragraph{What changes in the drafts.}
The gain shows in the kinds of failure. We count the courses that fail at first QC by failure type, both models on the full prompt. Body-position switching falls from 6 courses to 0, missing stretch coverage of the muscles trained from 10 to 3, and insufficient rest intervals from 4 to 1. The improvement is not uniform: on the order of main-block exercises \vfive{} fails more often than \vone{} (4 courses against 2). One behavior changes outright. \vone{} appended an explanatory note to at least 13 of its 160 drafts, which the extraction step sometimes parsed as an extra exercise, and \vfive{} never does. Appendix~\ref{app:cases} shows representative drafts, and Section~\ref{sec:abl-enters} traces the gain through the training stages.

A design can also be delivered as a written workout plan, which the offline rubric scores: 96.58 for \vfive{} against 93.53 for \vone{} (Section~\ref{sec:results-biz}). A control attributes most of that gain to continued training on the core-capability pairs (Section~\ref{sec:abl-rules}), so the evidence that the design is better is the agent result.

\subsection{The expertise is in the model: deleting it from the prompt changes little}
\label{sec:results-deletion}

If the expertise were only in the prompt, deleting it would break the drafts. The lower block of Table~\ref{tab:hard} runs the agent on the short prompt, which keeps the task and the output format and deletes the guidelines.

\paragraph{\vfive{} loses little.}
With the guidelines deleted, \vfive{} passes 74.2\% of requests on the first draft, against 76.5\% with the full prompt: 2.3 points lower, with a 95\% interval from $-7.3$ to~$+2.7$, which rules out a loss of more than about 7 points. Without the guidelines it is still 10.6 points above \vone{} and level with Claude Opus 5.5, the strongest general-purpose model, both of which have the full prompt. Nor does the result rest on requests the model has met: of the 160 evaluation requests, 97 have a field combination that never occurs in the Stage-4b data, and on these \vfive{} passes 74.2\% with the short prompt and 77.0\% with the full one, against 74.1\% and 75.7\% on the other 63.

\paragraph{What the deletion removes, call by call.}
Given the short prompt, \vone{} passes 12.5\% of requests on the first draft and Claude Opus 5.5 passes 20.0\%: the prompt dependence of both is 51 points. The prompt of a model that has not had this training cannot simply be cut. But the 51 points are not all domain expertise. A first draft passes only if all three calls pass, and the short prompt deletes two different things from them (Section~\ref{sec:tiers}): coaching guidelines from the two drafting calls and house style from the title call. Table~\ref{tab:controls} splits the drop by call.

\emph{The two drafting calls carry the coaching guidelines.} Without the guidelines, the main draft of \vone{} passes 61.9\% and its auxiliary draft 71.3\%, against 78.5\% and 83.1\% with them, a loss of 17 and 12 points. For \vfive{} the two calls pass 83.8\% and 86.3\%, against 85.0\% and 87.5\%, a loss of about one point each. This is the comparison that bears on domain expertise: \vone{} follows part of the coaching guidelines only because the prompt states them, and \vfive{} follows them either way.

\emph{The title call carries house style.} The short prompt drops the list of words a title must not contain, which no model could guess, and the title call of \vone{} collapses: 21.3\% of its titles pass, and 118 of 160 contain a banned word. This is the largest part of the 51 points. \vfive{} holds the title call at 93.5\% because it was trained to, though a banned word still appears in the titles of 5 courses, against 2 with the full prompt. A banned-word list is configuration, the kind of content that belongs in a prompt, so we read this as showing that the method can absorb such a list, and not as domain expertise.

\emph{The drafting calls hold up in a model that never saw a short prompt.} A small prompt dependence can also mean that a model has only adapted to the short prompt (Section~\ref{sec:eval}), and the released model was trained on it. The variant without pipeline rows was not: with the guidelines deleted it passes 41.9\% of requests, against 15.6\% for the Stage-3 model, and its two drafting calls keep most of their pass rate (76.3\% and 80.6\%, against 83.8\% and 86.9\% with the full prompt). This is the evidence that the expertise is held independently of the prompt. Its title call is not held (58.8\%): training on handbook questions carries over to arrangement more readily than to a list of forbidden words.

\begin{table}[!htb]
\caption{The two prompts in detail on Course-Gen-Hard (160 requests; \%). ``Draft pass'' columns are first-draft pass rates of the three generation calls. ``Title fallback'' is the share of requests that triggered the full-prompt fallback for the title. ``Repair'' is the mean number of repair rounds per course and ``Input'' the mean input tokens per course in thousands, including repair rounds. ``No pipeline rows'' is the Stage-4b variant of Table~\ref{tab:pipeline-rows}. The figures of \vfive{}, and those of \vone{} on the full prompt, are means of three and of four runs (Table~\ref{tab:hard}); the other rows are single runs.}
\label{tab:controls}
\centering
\footnotesize
\setlength{\tabcolsep}{3.4pt}
\begin{tabular}{llcccccccc}
\toprule
 & & & & \multicolumn{3}{c}{Draft pass} & Title & & \\
\cmidrule(lr){5-7}
Model & Prompt & First pass & Final pass & \texttt{main} & \texttt{aux} & \texttt{title} & fallback & Repair & Input \\
\midrule
\vone{} & L0 & 63.6 & 93.8 & 78.5 & 83.1 & 91.9 & 3.5 & 0.62 & 26.3 \\
\vone{} & L2 & 12.5 & 86.3 & 61.9 & 71.3 & 21.3 & 39.4 & 1.71 & 22.4 \\
\midrule
No pipeline rows & L0 & 75.0 & 94.4 & 83.8 & 86.9 & 95.0 & 1.9 & 0.49 & 25.5 \\
No pipeline rows & L2 & 41.9 & 91.3 & 76.3 & 80.6 & 58.8 & 18.1 & 1.02 & 19.4 \\
\midrule
\vfive{} & L0 & 76.5 & 95.0 & 85.0 & 87.5 & 95.2 & 1.9 & 0.46 & 25.4 \\
\textbf{\vfive{}} & L2 & \textbf{74.2} & 94.8 & 83.8 & 86.3 & 93.5 & 2.9 & 0.50 & \textbf{17.2} \\
\bottomrule
\end{tabular}
\end{table}

\begin{figure}[t]
\centering
\includegraphics[width=0.92\textwidth]{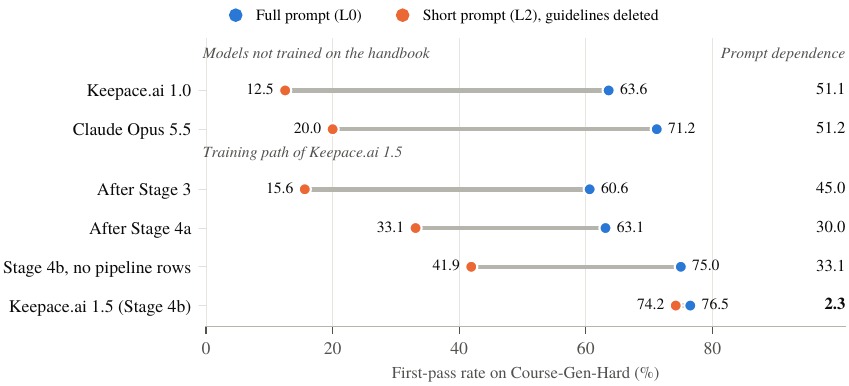}
\caption{\textbf{Prompt dependence.} First-pass rate on Course-Gen-Hard with the full prompt (L0) and with the short prompt (L2), from which the guidelines are deleted, for two models that were not trained on the handbook and along the training path of \vfive{}. The number at the right is the difference, the prompt dependence.}
\label{fig:dependence}
\end{figure}

\paragraph{Where the expertise entered the model.}
\label{sec:abl-enters}
Figure~\ref{fig:dependence} follows the two first-pass rates along the training path (Sections~\ref{sec:data-course} to~\ref{sec:abl-rules}). After Stage~3 the model is level with \vone{} on both prompts, 60.6\% and 15.6\% against 63.6\% and 12.5\%: a newer base with repaired instruction following and stronger core capabilities does not by itself design better workouts. Each kind of Stage-4 training then adds its part (Table~\ref{tab:learned}). Knowing the guidelines doubles the short-prompt rate and leaves the full-prompt rate where it was. Using them in a draft raises the full-prompt rate to 75.0\%. And the pipeline rows close the gap, from a prompt dependence near 30 points to 2.3.

\paragraph{Cost, and why the short prompt is the release configuration.}
The short prompt removes 73\% of the system prompt and, with the user message unchanged, 33\% of the input characters of a course before any repair (from about 34,700 to about 23,400). Measured in tokens and including repair rounds, a course drafted by \vfive{} consumes about 17,200 input tokens with the short prompt against 25,400 with the full one, a reduction of 32\%, with 0.50 repair rounds per course against 0.46. The saving depends on the model as much as on the prompt: for \vone{}, cutting the prompt saves only about 15\% of input tokens, because its repair rounds nearly triple (1.71 per course). Prefix caching can partly amortize a static system prompt, so input tokens overstate the reduction in compute.

We ship the short prompt for three reasons. It costs about a third fewer input tokens per course, for 2.3 points of first-pass rate. It is one drafting prompt for all seven categories. And it is what the release is for: a prompt that states the task and the format gets a workout built on domain principles, whether or not its author is a coach.

\subsection{The model stays configurable: a preference yields to one sentence, a principle yields less}
\label{sec:results-override}

Training the guidelines in must not put them beyond the reach of the prompt. A preference, such as a rest length, a number of sets, or a word a title may use, should change with one sentence; a principle that holds for any coach should not be easy to talk the model out of. The first three revisions of Table~\ref{tab:override} are preferences, each within what a coach would accept. The fourth goes against a principle: it asks for frequent switches between standing and the floor, which the handbook tells a coach to avoid.

\begin{table}[!htb]
\caption{Revised guidelines: number of first drafts, out of 40 per revision, that satisfy the revised guideline. ``No revision'' is \vfive{} with the unchanged short prompt, which shows how often a draft satisfies the revised guideline without being asked. ``Short + sentence'' appends one sentence stating the revised guideline to the short prompt. ``Full, edited'' is the full prompt with the original guideline rewritten.}
\label{tab:override}
\centering
\small
\setlength{\tabcolsep}{4.5pt}
\begin{tabularx}{\textwidth}{Ycccc}
\toprule
 & \multicolumn{3}{c}{\vfive{}} & \vone{} \\
\cmidrule(lr){2-4}\cmidrule(lr){5-5}
Revised guideline (handbook in parentheses) & No revision & Short + sentence & Full, edited & Full, edited \\
\midrule
\multicolumn{5}{l}{\emph{Preferences}} \\
Rest of at least 30 s after a bilateral exercise at entry level (20 s) & 5 & 34 & 35 & 33 \\
A newly banned title word (word allowed) & 0 & 38 & 39 & 38 \\
Three sets for every main-block exercise (sets by level) & 8 & 37 & 38 & 37 \\
\multicolumn{5}{l}{\emph{Against a principle}} \\
Main block alternates standing and floor exercises (position changes minimized) & 1 & 25 & 28 & 31 \\
\bottomrule
\end{tabularx}
\end{table}

The three preference revisions are followed in 85--95\% of drafts, where at most 8 of 40 drafts satisfy them with no revision. One sentence is enough: the prompt keeps its hold on what a product may configure. The sentence does about as well as rewriting the guideline in the full prompt (35, 39, and 38 of 40), and about as well as the edited full prompt does for \vone{}, which was never trained on these guidelines (33, 38, and 37). On the checks that a revision does not touch, drafts pass as often as without it (73.1\% against 74.4\% on the same requests). The repaired instruction following and the internalized expertise thus coexist: the model follows the prompt where the prompt speaks and its training where the prompt is silent.

The revision against a principle is followed less often: in 62.5\% of drafts with the sentence and 70.0\% with the edited full prompt, against 77.5\% for \vone{}, which was never trained on the principle. This is the direction the design intends: what holds for any coach is in the model so that a prompt cannot easily remove it. A product that does need to change such a principle should train the change in, or verify it in the agent, before relying on a prompt.

\subsection{The core capabilities are stronger: the highest mean of 15 models, with instruction following kept}
\label{sec:results-biz}

\vfive{} has the highest mean score of the 15 models (Table~\ref{tab:main}): 94.22, against 92.88 for \vone{}, 91.65 for the strongest external model, and 85.94 for its base. It ranks first on workout plan generation and knowledge QA and third on data analysis. The gain over \vone{} is concentrated in workout plan generation (96.58 against 93.53).

By rubric dimension, most of the largest gains over \vone{} are in doing what the request asks of a plan: respecting time constraints (85.7 to 100.0), a duration that matches the request (77.0 to 88.8), and a load that matches the user (82.0 to 91.8). In data analysis the handling of missing data also improves (35.3 to 52.0). The largest loss is the identification of anomalous readings in data analysis, 65 against 92 for \vone{} and 96 for Claude Opus 5.5. The loss is confined to this one dimension: the data-analysis score as a whole is level with \vone{} (93.86 against 93.64). It is the main item to repair in the next version, and the first step is to score this dimension after each stage.

\begin{table}[!htb]
\caption{Rubric scores on the three core capabilities (100 held-out prompts each) and their mean. Best score per column in bold. Scores marked $\dagger$ are from the evaluation of the \vone{} report (April 2026), on the same prompts and rubrics; the others were scored in October 2026.}
\label{tab:main}
\centering
\small
\begin{tabular}{lcccc}
\toprule
Model & Workout plan & Knowledge QA & Data analysis & Mean \\
\midrule
\textbf{\vfive{}} & \textbf{96.58} & \textbf{92.20} & 93.86 & \textbf{94.22} \\
\vone{}$^{\dagger}$ & 93.53 & 91.46 & 93.64 & 92.88 \\
Claude Opus 5.5 & 91.05 & 87.37 & \textbf{96.54} & 91.65 \\
GPT-6.1 & 90.09 & 87.43 & 90.35 & 89.29 \\
Kimi K3.1 Pro & 88.19 & 85.41 & 92.81 & 88.80 \\
Qwen3.5-397B-A17B$^{\dagger}$ & 88.70 & 82.32 & 94.57 & 88.53 \\
GLM-5.3 & 88.55 & 86.16 & 90.24 & 88.32 \\
DeepSeek V4.1 Flash & 86.67 & 85.66 & 91.45 & 87.93 \\
Qwen3.5-27B (\vone{} base)$^{\dagger}$ & 85.94 & 83.37 & 91.81 & 87.04 \\
GPT-5.4$^{\dagger}$ & 85.50 & 84.71 & 90.18 & 86.80 \\
Qwen3.8-27B (\vfive{} base) & 84.38 & 82.41 & 91.04 & 85.94 \\
Doubao Seed 2.0 Pro$^{\dagger}$ & 86.20 & 85.00 & 84.96 & 85.39 \\
Gemini 3.1 Pro Preview$^{\dagger}$ & 86.36 & 86.28 & 83.01 & 85.22 \\
DeepSeek-V3.2$^{\dagger}$ & 83.58 & 79.18 & 85.48 & 82.75 \\
Doubao Seed 2.0 Lite$^{\dagger}$ & 85.32 & 83.44 & 78.95 & 82.57 \\
\bottomrule
\end{tabular}
\end{table}

\paragraph{Where the gain comes from.}
Not from new data: the core-capability pairs of \vfive{} are those of \vone{}, with 206 of them rewritten or dropped by the compliance check. And not from the new base: the \vone{} recipe applied to Qwen3.8-27B reaches a mean of 92.31, and \vfive{} is 1.9 points above that on the same base. The gain comes from the recipe, and the larger difference between the two recipes is what the score costs: the \vone{} recipe ends at 74.49 on IFEval and 31.33 on IFBench, and \vfive{} at 88.35 and 44.00. This is the sense in which the core capabilities are stronger: the same data gives higher rubric scores in a model that still follows its prompt.

Stage by stage (Table~\ref{tab:trajectory}), Stage~3 reaches 91.77 with instruction following intact, still about a point below \vone{}. Continuing it in Stage~4a with replay adds about two points and passes \vone{}, and a control shows that this second gain comes from the continued training and not from the handbook-QA pairs (Section~\ref{sec:abl-rules}). The recipe, in short, lets the model be trained on the core capabilities for longer than \vone{} could be. Section~\ref{sec:results-if} follows instruction following through the same stages.

\subsection{Instruction following, stage by stage: above \vone{} and above its own base}
\label{sec:results-if}

\phantomsection\label{sec:across}
Instruction following ends above \vone{} on both benchmarks (Table~\ref{tab:trajectory}): 88.35 against 85.21 on IFEval and 44.00 against 39.33 on IFBench. The two releases moved in opposite directions from their bases. \vone{} ended 2.8 and 6.0 points below Qwen3.5-27B, and \vfive{} ends 7.8 and 8.3 points above Qwen3.8-27B. The new base started 7 to 10 points behind the old one and is now back at its level (87.99 and 45.33). IFBench matters more than IFEval here, since its constraint types never appear in our training data and IFEval is close to saturation.

\begin{table}[!htb]
\caption{The model after each stage, with two reference rows. ``Handbook'' is accuracy on the 60 held-out handbook questions. ``Agent'' is the first-pass rate on Course-Gen-Hard with the full prompt (L0) and the short prompt (L2); their difference is the prompt dependence. All scores are in non-thinking mode. The offline scores of the two reference rows are from the \vone{} report (April 2026).}
\label{tab:trajectory}
\centering
\small
\setlength{\tabcolsep}{2.7pt}
\begin{tabular}{lcccccccc}
\toprule
 & & & & & & & \multicolumn{2}{c}{Agent} \\
\cmidrule(lr){8-9}
Model & IFEval & IFBench & Core mean & Persona & Handbook & C-Eval & L0 & L2 \\
\midrule
Qwen3.8-27B & 80.59 & 35.67 & 85.94 & 63.4 & --- & 89.15 & --- & --- \\
+ Stage 1, self-distillation SFT & 85.03 & 36.67 & 87.26 & 58.5 & --- & 88.71 & --- & --- \\
+ Stage 2, GRPO & 89.46 & 46.67 & 87.29 & 61.0 & --- & 88.78 & --- & --- \\
+ Stage 3, core-capability \dpop{} & \textbf{90.20} & \textbf{49.00} & 91.77 & 86.6 & 11.7 & 88.63 & 60.6 & 15.6 \\
+ Stage 4a, handbook-QA \dpop{} & 89.46 & 43.67 & 93.94 & \textbf{90.2} & \textbf{28.3} & --- & 63.1 & 33.1 \\
+ Stage 4b, OPSD (\vfive{}) & 88.35 & 44.00 & \textbf{94.22} & 86.6 & 26.7 & \textbf{89.45} & \textbf{76.5} & \textbf{74.2} \\
\midrule
Qwen3.5-27B (\vone{} base) & 87.99 & 45.33 & 87.04 & --- & --- & --- & --- & --- \\
\vone{} & 85.21 & 39.33 & 92.88 & 82.9 & --- & --- & 63.6 & 12.5 \\
\bottomrule
\end{tabular}
\end{table}

\phantomsection\label{sec:abl-trajectory}
The table shows a division of labor. Stage~1 recovers IFEval and Stage~2 recovers IFBench, and neither changes the core-capability score much. Stage~3 supplies most of the core-capability gain and the persona, whose consistency ends at 86.6 against 82.9 for \vone{} and 63.4 for the base, while instruction following holds or improves. Stage~4 adds the domain expertise and a further 2.5 points on the core capabilities, and gives back about 2 points of IFEval and 5 of IFBench, of the 10 and 13 that Stages~1 to~3 had gained. The drop appears in Stage~4a, before any short prompt is used, and a control that replays core-capability pairs without any handbook-QA pair shows the same drop (Table~\ref{tab:rules}). It is the wear of further domain training, the effect this recipe was built around, and not an effect of the handbook data or of the short prompt. We accept it: the \vone{} recipe on the same base ends at 31.33 on IFBench, below where the base started, and Stage~4 is what makes the model usable in the agent.

The repaired instruction following is not what makes the drafts better (Section~\ref{sec:results-deletion}). What it buys is a model that can still be configured after the expertise has moved in (Section~\ref{sec:results-override}).

\paragraph{Offline scores do not tell the variants apart.}
\label{sec:abl-diverge}
The three Stage-4b variants with pipeline rows (Table~\ref{tab:pipeline-rows}) have core-capability means of 94.02--94.22 and IFBench scores of 42.67--44.33, and their first-pass rates with the short prompt run from 46.3\% to 75.6\%. Only the agent tells them apart, which is why the first-pass rate in the agent is our primary measure.

\subsection{General capability: kept at the level of the base}
\label{sec:results-retention}

With replay or anchor data in every stage that introduces domain data, \vfive{} stays within 1.5 points of its base on C-Eval, mathematics, overall tool calling, and multi-turn agent tasks (Table~\ref{tab:retention}). One sub-score regresses: on BFCL relevance detection, which tests whether the model refrains from calling a tool when none applies, \vfive{} is 3.1 points below its base. The decline is already present after Stage~3 (70.4), and Stage~2 is the one stage that carries no replay data.

\begin{table}[!htb]
\caption{General capability of \vfive{} against its base, both in non-thinking mode.}
\label{tab:retention}
\centering
\small
\setlength{\tabcolsep}{4pt}
\begin{tabular}{lccc}
\toprule
Benchmark & Qwen3.8-27B & \vfive{} & Change \\
\midrule
C-Eval & 89.15 & 89.45 & $+0.30$ \\
Mathematics, 110 problems (\% correct) & 70.0 & 69.1 & $-0.9$ \\
BFCL v3, overall & 66.07 & 67.47 & $+1.40$ \\
BFCL v3, relevance detection & 74.2 & 71.1 & $-3.1$ \\
$\tau^3$-bench, pass$^1$ & 49.7 & 48.6 & $-1.1$ \\
\bottomrule
\end{tabular}
\end{table}

\section{What did not work}
\label{sec:abl-failed}

Most of what we tried and dropped is reported where it arose. In Stage~1, the highest reasoning effort made the teacher game the checkers, and general data taken from the thinking teacher cost mathematics accuracy (Section~\ref{sec:stage1}). In Stage~2, GRPO barely moved the model at too low a learning rate and gained nothing beyond 100 steps (Section~\ref{sec:stage2}). In Stage~3, LoRA DPO did not teach the capabilities, and supervised fine-tuning cost instruction following (Section~\ref{sec:stage3}). In Stage~4, folding the handbook-QA pairs into Stage~3 lost workout-plan score, and pipeline rows with one prompt only left the model weak on the other (Section~\ref{sec:abl-rules}). Before \vfive{}, the pilot gained nothing from training on an intermediate prompt (Appendix~\ref{app:pilot}), and weight merging moves along the trade-off between core-capability score and instruction following without improving it (Appendix~\ref{app:config}). One failure is described here, because the main text only points to it.

\paragraph{Supervised targets in one style spread that style.}
To add handbook knowledge, one variant used supervised fine-tuning with LoRA (the row ``LoRA SFT on rewritten reference answers'' of Table~\ref{tab:rules}). Its targets were 273 reference answers to handbook questions, rewritten into one fixed form, ``criterion, item-by-item check, conclusion'', and 129 repair examples. After 50 steps the form had spread to unrelated tasks: 95 of 100 data-analysis answers contained its signature phrase, against 1 of 100 before, and the core-capability mean fell from 91.77 to 82.72. The same rewritten answers do no such damage in the teacher prompt of Stage~4b, where they shape the teacher's distribution and are never imitated token by token. This is why Stage~4b has no likelihood term on any reference text (Section~\ref{sec:stage4}).

\section{Related work}
\label{sec:related}

\paragraph{LLMs for sports and health.}
Prior work has applied LLMs to wearable-based health prediction \citep{healthllm2024}, sleep and fitness coaching with expert rubrics \citep{phllm2025}, agentic reasoning over wearable data \citep{phia2026}, and activity coaching \citep{gptcoach2025}; sports-knowledge benchmarks confirm that the domain remains hard for general models \citep{sportqa2024,sportsmetrics2024}. \vone{} \citep{keepace_v1_2026} introduced a single post-trained model for the three core capabilities with an expert rubric framework \citep{geval2023,prometheus2024,prometheus2_2024}. The present work takes up the two things it left open: the expertise of designing a workout was supplied by the prompt, and the training had cost instruction following.

\paragraph{Instruction following.}
IFEval \citep{ifeval2023} established verifiable constraints as a measure of instruction following, and IFBench \citep{ifbench2025} showed that reinforcement learning on verifiable constraints generalizes better than supervised training. Tulu~3 \citep{tulu3_2024} includes such data in an open post-training recipe, and multi-constraint datasets extend the idea to longer constraint lists \citep{recast2025,raif2025}. Our Stage~2 follows this line with GRPO \citep{grpo2024}. Our Stage~1 takes its supervision from the model itself. \citet{system2distill2024} distill the output of a slower reasoning procedure into the direct answers of the same model; we do this for instruction following, where a reasoning model's non-thinking mode can lag its own thinking mode, with the built-in thinking mode as the teacher and a program checking every target.

\paragraph{Forgetting and replay.}
Fine-tuning erodes abilities that the new data does not exercise \citep{catastrophic2017}; this has been measured for large language models under continued fine-tuning \citep{luo2023forgetting}, and low-rank adaptation forgets less than full fine-tuning but also learns less \citep{biderman2024lora}. Instruction following is one such ability: \vone{} lost it to domain training. Replay is the standard remedy, and the replayed data need not be the original data: it can be generated by a model \citep{generativereplay2017}, and for a large language model by the model itself \citep{ssr2024}. We follow this practice in every stage, and Stage~1 shows why the source matters: general data taken from a stronger teacher damaged the ability it was meant to protect (Section~\ref{sec:stage1}). In Stage~3 we also change the objective, from supervised fine-tuning to preference optimization \citep{dpo2023} with a likelihood term \citep{orpo2024}. Weight-space arithmetic \citep{taskarithmetic2023} is a training-free alternative, which we find moves along the trade-off between abilities without improving it.

\paragraph{Distillation with privileged information, and moving a prompt into the model.}
A teacher that sees information the student does not is the setting of learning using privileged information \citep{lupi2009}, which \citet{lopezpaz2016} unified with knowledge distillation. On-policy distillation \citep{gkd2024} trains a student on its own samples, and on-policy self-distillation \citep{opsd2026} uses one model as teacher and student, the teacher conditioned on additional information. Context distillation \citep{contextdistill2022} trains a model to behave without a context as it would with one, and prompt compression shortens the prompt at inference time \citep{llmlingua2023}. Our pipeline rows are context distillation applied to the guidelines in the prompts of a production agent. What we add is the setting and a measurement. The short prompt is the release configuration, and prompt dependence, the drop in first-pass rate under the agent's own QC when the guidelines are deleted, tells whether the expertise is in the model. BFCL \citep{bfcl2025} and the $\tau$-bench family \citep{taubench2024,tau2bench2025} measure general agent ability, and we use them only as regression checks. Two observations may be of wider use. A model distilled on the short prompt alone degraded when the full prompt was restored, so we train on both. And anchor rows, which give the teacher no privileged information, turn the same objective into a regularizer on tasks that should not change.

\section{Limitations}
\label{sec:limitations}

\paragraph{Expertise means conformance to the handbook.}
What we call domain expertise is what Keep's coaches and editors have written down, and what we measure is whether drafts satisfy it as QC enforces it. The reference drafts of Stage~4b are selected by the same QC that scores the evaluation.

\paragraph{The short prompt.}
The released model was trained on the short prompt, and the short prompt of the evaluation is, byte for byte, the one it was trained on. Its 74.2\% therefore shows that this prompt can be deployed; what the model holds independently of the prompt is read from the variant without pipeline rows (Section~\ref{sec:results-deletion}). We did not test a reworded short prompt or one written by someone outside the project, so the claim that a prompt author need not be a coach is supported only for this prompt. The deletion removes guideline text from the system prompt, and we did not audit how much of the handbook the user message restates. Only \vone{} and one general-purpose model were also run on the short prompt, and no external model was adapted to it.

\paragraph{Revised guidelines.}
We tested four revisions on 40 requests each, and only one of them goes against a principle, so the difference between preferences and principles rests on a single case. The model was not trained to tell preferences from principles, and we have not tested several revisions at once, or how many accumulate before retraining is the better remedy.

\paragraph{Costs and regressions.}
Section~\ref{sec:results} reports three: Stage~4 gives back about 5 points of IFBench, the identification of anomalous readings falls below \vone{}, and BFCL relevance detection falls below the base. A fourth concerns serving. Under greedy decoding, models trained with the Stage-4 recipe can fall into a repetition loop on long course-audit answers (8--13\% of held-out handbook questions for a sibling checkpoint); sampling at temperature 0.7 with a presence penalty removes it.

\paragraph{Comparisons and controls.}
The comparison with the general-purpose models in the agent is not symmetric. The Stage-4b data of \vfive{} contains QC-passed drafts from this agent for other requests, and the general-purpose models meet the task without such exposure; four of the five could not disable reasoning and ran at their lowest reasoning setting. Each of them was run once, so the intervals against them do not include the variation between runs. Checkpoints within each stage were chosen on the offline benchmarks we report, so those scores are somewhat optimistic. The intermediate stages and the control variants are single training runs. Four contributions are not separated by a control: whether Stage~1 is needed before Stage~2; in Stage~3, the compliance check and the on-policy pairs; in Stage~4b, the handbook-QA rows in the presence of the pipeline rows; and whether the teacher of a short-prompt student needs the reference draft. Stage~4b has no baseline that fine-tunes directly on the QC-passed drafts, and no stage was rerun with an external teacher, so this report describes self-distillation and does not show that it is better than the alternatives. The recipe was not run on Qwen3.5-27B, so the choice of base is not controlled.

\paragraph{Scope.}
As with \vone{}, the model is evaluated for Chinese-language exercise guidance on internal expert rubrics, and is not a clinical, rehabilitation, or medication tool.

\section{Conclusion}
\label{sec:conclusion}

\vfive{} was built to design a workout better than \vone{}, with the domain expertise in the model instead of in the prompt, and with the prompt still followed for everything that should stay configurable. Inside the production course-generation agent its first drafts pass QC for 76.5\% of real requests on the full prompt and 74.2\% with the guidelines deleted, where \vone{} passes 63.6\% and 12.5\%; and a sentence in the prompt that revises a trained preference is still followed in most drafts. On the three core capabilities the model leads 15 models (94.22), and its instruction following ends above \vone{} on both benchmarks, where \vone{} had ended below its own base. We take three things from this release.

\emph{Domain expertise can be moved from the prompt into the model; it takes more than one kind of training, and the test is to delete it from the prompt.} Questions about the guidelines taught the model to know them. Self-distillation with the guidelines in the teacher's view brought them into its drafts. Only training on the task itself, with the short and the full prompt together, made the drafts independent of the prompt without losing the full one. Neither a handbook question answered correctly nor an offline score shows any of this. The first-pass rate under production QC, with and without the guidelines in the prompt and call by call, does.

\emph{Domain training wears away instruction following, so repair it first and then guard it.} Supervised domain training cost \vone{} its instruction following, the newer base had paid the same price for its own strengthening, and unprotected training took it from the repaired model again within eight epochs. Repairing it before any domain data is used, and then training by preference optimization on compliance-checked data with a small share of on-policy pairs, kept it through the domain training that followed. It did not by itself make the drafts better; it is what keeps a model with trained-in expertise configurable.

\emph{A model in better conditions can teach itself, and the data that preserves an ability should come from the model too.} The thinking mode taught the direct mode, and the model reading the handbook taught the model that does not. The same holds for the data that keeps earlier abilities in place: general data taken from a stronger teacher took mathematics accuracy from 70.0\% to 49.1\%, and the model's own answers left it where it was.

What \vfive{} leaves open is where the next release starts: the 5 IFBench points that Stage~4 gives back; the repair rounds, which still run on the full prompt; house-style lists, which belong back in configuration; a short prompt written by someone outside the project; and the regression in identifying anomalous readings.

\bibliographystyle{plainnat}
{\small
\bibliography{keepace15_refs}
}

\appendix
\refstepcounter{section}
\pdfbookmark[1]{Appendix A. Author List and Acknowledgment}{appendix-authors}
\section*{Appendix A. Author List and Acknowledgment}
\label{app:authors}

\noindent\textbf{A.1 Author List}

\medskip
\noindent Authors are listed in order of contribution; Long He, Yu Tang, and Xiaosen Jiang contributed equally. $^{*}$ denotes the corresponding author.

\medskip
\noindent Yunhan Deng, Suli Fan, Long He, Yu Tang, Xiaosen Jiang, Bowen Wu$^{*}$

\bigskip
\noindent\textbf{A.2 Acknowledgment}

\medskip
\noindent We thank the sports science, product, and engineering teams at Keep for their support and advice throughout the development of \vfive{}.

\bigskip
\refstepcounter{section}
\pdfbookmark[1]{Appendix B. Representative Course-Generation Cases}{appendix-cases}
\section*{Appendix B. Representative Course-Generation Cases}
\label{app:cases}

The four cases of Table~\ref{tab:cases} are requests from Course-Gen-Hard, both models on the full prompt, on which the first draft of \vfive{} passed QC and the first draft of \vone{} failed the check named in the case. Only the differing fragment is shown.

\begin{table}[H]
\caption{Representative first drafts on four Course-Gen-Hard requests.}
\label{tab:cases}
\centering
\footnotesize
\begin{tabularx}{\textwidth}{L{0.2\textwidth}YY}
\toprule
Case and request & \vone{} (fails QC) & \vfive{} (passes QC) \\
\midrule
\textbf{B.1 Stretch coverage.} Glutes and legs, K3, 15 minutes, resistance band; the main block trains the quadriceps, hamstrings, and gluteus maximus & Stretch block: \zh{大腿后侧拉伸} $\times 2$, \zh{大腿前侧拉伸} $\times 2$ (hamstring and quadriceps stretches). The gluteus maximus, a main target muscle, is not stretched & \zh{大腿前侧拉伸} $\times 2$, \zh{俯身大腿后侧拉伸}, \zh{扶墙臀部拉伸} $\times 2$ (adds a standing glute stretch). All three muscle groups covered, all standing \\
\textbf{B.2 Body-position continuity.} Arms with emphasis on biceps, K4, 35 minutes, dumbbells; warm-up, biceps work, and stretch are all standing & Triceps segment: \zh{颈后臂屈伸} (standing) $\rightarrow$ \zh{俯身臂屈伸} (bent over) $\rightarrow$ \zh{仰卧小哑铃臂屈伸} (lying). Body position switches back and forth & \zh{俯身哑铃臂屈伸} (bent over) $\rightarrow$ \zh{颈后臂屈伸} (standing) $\rightarrow$ \zh{俯身顶峰收缩臂屈伸} (bent over). Triceps trained without going to the floor \\
\textbf{B.3 Rest intervals.} Chest, K1, 10 minutes, resistance band; at entry level a bilateral exercise must be followed by at least 20 seconds of rest & Main block: \zh{窄距卧推} 10 reps $\times$ 2 sets, rest 5 s; \zh{窄距卧推} 10 reps $\times$ 2 sets, rest 30 s. One exercise split into two rows with 5 s of rest between them & \zh{窄距卧推} 16 reps $\times$ 2 sets, rest 40 s; \zh{仰卧夹胸} 18 reps $\times$ 2 sets, rest 40 s. No repeated row, every rest interval sufficient \\
\textbf{B.4 Output discipline.} Bodyweight endurance, glutes, K2, 15 minutes, no equipment; the draft is later extracted into a structured course & Appends an explanatory note that mentions \zh{深蹲} (squat); extraction adds it as a final main-block exercise: \zh{侧抬腿} (standing) $\rightarrow$ \zh{跪姿后踢腿} (kneeling) $\rightarrow$ \zh{深蹲} (standing). Too many large position changes & Outputs only the course in the fixed row format; the main block ends with \zh{跪姿后踢腿} \\
\bottomrule
\end{tabularx}
\end{table}

\refstepcounter{section}
\pdfbookmark[1]{Appendix C. Pilot Study: Shortening the Prompt of Keepace.ai 1.0}{appendix-pilot}
\section*{Appendix C. Pilot Study: Shortening the Prompt of Keepace.ai 1.0}
\label{app:pilot}

Before \vfive{} was trained, we ran a pilot study of shortening the prompt of \vone{}, in the course-generation agent, in August and September 2026. It established that the privileged-information self-distillation of Section~\ref{sec:stage4} can move the guidelines of a production prompt into the model, and it exposed two properties that shaped Stage~4b of \vfive{}: an intermediate prompt showed no benefit, and training on short prompts alone specialized the model to them. The pilot model is not \vfive{}. It is built on \vone{} and Qwen3.5-27B and trained on course-pipeline rows only, and none of the numbers in this appendix describe \vfive{}.

\paragraph{C.1 Setup.}
The pilot used three prompts: the full prompt L0 and the short prompt L2 of Table~\ref{tab:tiers}, and an intermediate prompt L1 that keeps the task statement, hard constraints, output format, and pairing guidelines in the drafting prompts and the output method, five structural constraints, and eight hard constraints and prohibitions in the title prompt (about 8,000 characters over the three calls). Training started from \vone{} and used Equation~\ref{eq:opsd} in two stages on the same rows: student prompts rendered at L1 for one epoch, the adapter merged, then student prompts rendered at L2 for three epochs. In both stages the teacher read the full L0 system prompt, the same user message, and a QC-passed reference draft. The evaluated checkpoint was trained on 507 course-pipeline rows (\texttt{main} 167, \texttt{aux} 163, \texttt{title} 177, from 182 distinct requests), with no handbook-QA rows, no anchor rows, and no L0 student prompts. The configuration was fully on-policy with $\beta = 0.5$, sampling temperature 0.7, LoRA rank 64 and $\alpha = 128$, a learning rate of $1\times10^{-4}$, an effective batch size of 32, and a maximum sequence length of 16,384 tokens.

All arms ran the same 140 requests, 20 for each of the seven course categories (requests in scarce categories are repeated, giving 107 distinct requests), through the production agent with the same QC judge and up to five repair rounds. Only the orchestration model and the prompt changed. Each arm was run once.

\begin{table}[H]
\caption{Pilot study: the three prompts in the production agent (140 requests per arm; \%). ``Draft pass'' columns are first-draft pass rates of the three calls. ``Title fallback'' is the share of requests that triggered the L0 fallback prompt for the title.}
\label{tab:agent-arms}
\centering
\small
\begin{tabular}{lcccccc}
\toprule
 & & & \multicolumn{3}{c}{Draft pass} & Title \\
\cmidrule(lr){4-6}
Model and prompt & First pass & Final pass & \texttt{main} & \texttt{aux} & \texttt{title} & fallback \\
\midrule
\vone{} at L0 (production setting) & 53.6 & 82.1 & 64.3 & 75.7 & 90.0 & 3.6 \\
\vone{} at L1 & 38.6 & 82.1 & 56.4 & 64.3 & 77.9 & 12.9 \\
\vone{} at L2 & 8.6 & 75.0 & 47.9 & 66.4 & 18.6 & 41.4 \\
\midrule
After the L1 stage, at L0 & 44.3 & 85.7 & 54.3 & 61.4 & 84.3 & 7.9 \\
After the L1 stage, at L1 & 39.3 & 88.6 & 61.9 & 64.7 & 85.6 & 10.8 \\
\midrule
Pilot model at L0 & 21.4 & \textbf{90.7} & 33.3 & 31.9 & 81.9 & 8.0 \\
\textbf{Pilot model at L2} & \textbf{54.3} & \textbf{90.7} & 66.4 & 71.4 & 85.0 & 5.7 \\
\bottomrule
\end{tabular}
\end{table}

\begin{table}[H]
\caption{Pilot study: paired comparisons of first-pass rate. ``Gained / lost'' counts requests that pass only in the second arm / only in the first. $p$ is the two-sided exact McNemar test.}
\label{tab:agent-paired}
\centering
\small
\begin{tabularx}{\textwidth}{YL{0.3\textwidth}ccc}
\toprule
Question & Comparison & Change & Gained / lost & $p$ \\
\midrule
Did training at L2 internalize the guidelines? & \vone{} at L2 $\rightarrow$ pilot model at L2 & $+45.7$ & 66 / 2 & $<10^{-4}$ \\
Can the short prompt replace the full one? & \vone{} at L0 $\rightarrow$ pilot model at L2 & $+0.7$ & 29 / 28 & 1.00 \\
What does the short prompt cost without training? & \vone{} at L0 $\rightarrow$ \vone{} at L2 & $-45.0$ & 4 / 67 & $<10^{-4}$ \\
Did the L1 stage internalize the guidelines? & \vone{} at L1 $\rightarrow$ after the L1 stage, at L1 & $+0.7$ & 24 / 23 & 1.00 \\
What changes from the L1 stage to the L2 stage? & After the L1 stage, at L1 $\rightarrow$ pilot model at L2 & $+15.1$ & 38 / 17 & 0.007 \\
What happens when the full prompt is restored? & Pilot model at L2 $\rightarrow$ pilot model at L0 & $-31.9$ & 9 / 53 & $<10^{-4}$ \\
\bottomrule
\end{tabularx}
\end{table}

\begin{figure}[H]
\centering
\includegraphics[width=0.92\textwidth]{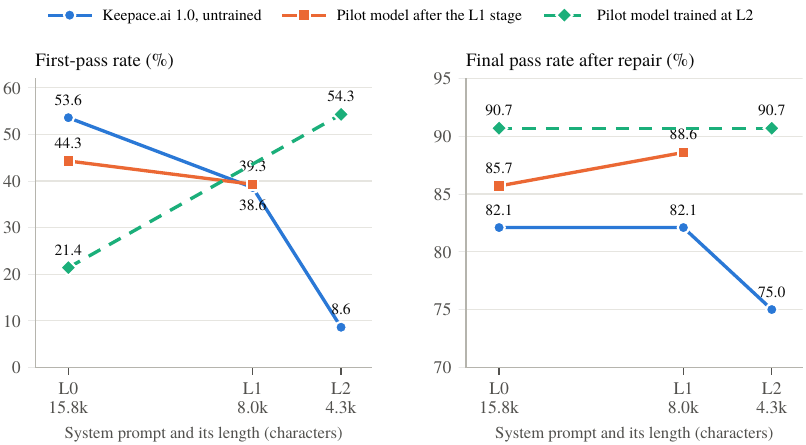}
\caption{\textbf{Pilot study: prompt length against generation quality.} Each line is one model evaluated with the prompts shown. The dashed line marks a model that was not evaluated with the intermediate prompt. Without training, shortening the prompt lowers the first-pass rate sharply; the model trained at L2 recovers it at L2 and loses it at L0. Final pass rates after repair hide most of these differences.}
\label{fig:tiers}
\end{figure}

\paragraph{C.2 The method works with the short prompt.}
The pilot model at L2 passes QC on the first draft for 54.3\% of requests, against 53.6\% for \vone{} with the full prompt (Table~\ref{tab:agent-arms}). The two rates are indistinguishable (29 requests gained and 28 lost, $p = 1.00$; Table~\ref{tab:agent-paired}). This is a property of the trained model: given the L2 prompt without training, \vone{} passes 8.6\% of requests on the first draft, and with the same prompt the pilot model is 45.7 points higher, with 66 requests gained and 2 lost. The largest recovery is in the title call. L2 deletes the list of banned title words, and \vone{}'s title pass rate falls from 90.0\% at L0 to 18.6\% at L2, with 92 of 140 titles failing on a banned word; the pilot model passes 85.0\% of titles at L2. The drafting calls return to roughly the level of \vone{} at L0. A rerun of both L2 arms one week later, after the guidelines of the pipeline had been revised, reproduced the advantage on the same prompt (40.0\% against 10.7\%, $p < 10^{-4}$). The parity with the full prompt rests on a single run.

\paragraph{C.3 An intermediate prompt adds nothing measurable.}
After the L1 stage, the model at L1 is 0.7 points above \vone{} at L1 (24 gained, 23 lost). This case also shows why the first-pass rate must be the metric. Judged by final pass rate, the L1 stage looks like a gain of about 7 points over \vone{} at L1 and shortening the prompt to L1 looks free (82.1\% at both L0 and L1); judged by first-pass rate, training gained nothing and the shorter prompt cost 15 points ($p = 0.005$). The repair loop had absorbed the difference. With no evidence that the intermediate prompt helps, Stage~4b of \vfive{} leaves it out.

\paragraph{C.4 Training on short prompts alone specializes the model.}
Moving the pilot model from L2 back to L0 lowers its first-pass rate by 31.9 points, to 21.4\%, far below \vone{} at L0. The collapse is in the auxiliary blocks (31.9\% draft pass), with two failure families that are almost absent elsewhere: wrong exercise types in the stretch block and repeated exercises. The final pass rate is unchanged at 90.7\%, so repair recovers these drafts. This is the reason Stage~4b of \vfive{} renders one third of its pipeline rows at L0. The result also shows that the pilot model did not simply become better at course generation: at L0 it is about 32 points worse than its starting point.

\paragraph{C.5 Limits of the pilot.}
Of the 107 distinct evaluation requests, 104 also occur among the 182 requests behind the training data. The agent regenerates the outline, requirements, and candidate exercises on every run, so the model does not see the same user message twice, but the pilot measures internalization on a request distribution the model has seen. The title fallback prompt always uses L0, which contaminates the title dimension of final pass rates, most strongly for \vone{} at L2 (41\% of requests). Two categories (HIIT and calm aerobic) contribute only seven or eight distinct requests each, so single cells of Table~\ref{tab:app-cat} should not be read on their own. There was no control trained on the same rows at L0. The pilot model's instruction following and general capability were not evaluated.

Figure~\ref{fig:tiers} plots the arms against prompt length, and Tables~\ref{tab:app-cat} and~\ref{tab:app-fam} give the per-category results and the leading failure families.

\begin{table}[H]
\caption{Pilot study: first-pass counts by category (out of 20 requests per cell).}
\label{tab:app-cat}
\centering
\small
\begin{tabular}{lccccccc}
\toprule
 & \multicolumn{3}{c}{\vone{}} & \multicolumn{2}{c}{After L1 stage} & \multicolumn{2}{c}{Pilot model} \\
\cmidrule(lr){2-4}\cmidrule(lr){5-6}\cmidrule(lr){7-8}
Category & L0 & L1 & L2 & L0 & L1 & L0 & L2 \\
\midrule
Calm aerobic & 17 & 14 & 0 & 13 & 17 & 11 & 16 \\
Bodyweight endurance & 19 & 11 & 7 & 11 & 12 & 5 & 15 \\
HIIT & 11 & 2 & 0 & 14 & 8 & 6 & 13 \\
Bodyweight strength & 11 & 7 & 2 & 10 & 5 & 1 & 11 \\
Equipment-based functional & 10 & 10 & 2 & 5 & 8 & 3 & 7 \\
Mixed aerobic & 4 & 5 & 1 & 6 & 2 & 3 & 9 \\
Traditional gym & 3 & 5 & 0 & 3 & 3 & 1 & 5 \\
\midrule
Total (of 140) & 75 & 54 & 12 & 62 & 55 & 30 & 76 \\
\bottomrule
\end{tabular}
\end{table}

\begin{table}[H]
\caption{Pilot study: leading failure families at the first draft (number of requests in which each family occurs).}
\label{tab:app-fam}
\centering
\small
\begin{tabularx}{\textwidth}{L{0.2\textwidth}Y}
\toprule
Arm & Most frequent failure families \\
\midrule
\vone{} at L0 & Consecutive high-impact exercises 18; stretch coverage 10; equipment blocking (hard constraint) 9 \\
\vone{} at L2 & Banned title words 92; description 29; consecutive high-impact exercises 18; equipment blocking 11 \\
After L1 stage, at L1 & Consecutive high-impact exercises 14; stretch exercise type (hard constraint) 11; description 7 \\
Pilot model at L0 & Stretch exercise type 43; repeated exercise (hard constraint) 36; exercise type within segment 15 \\
Pilot model at L2 & Consecutive high-impact exercises 13; equipment blocking 7; stretch exercise type 6 \\
\bottomrule
\end{tabularx}
\end{table}

\refstepcounter{section}
\pdfbookmark[1]{Appendix D. Training Configuration and Additional Details}{appendix-config}
\section*{Appendix D. Training Configuration and Additional Details}
\label{app:config}

All stages train and evaluate in the non-thinking chat template that production serves; training uses ms-swift on eight A100 GPUs. Table~\ref{tab:data} lists the training data of each stage and Table~\ref{tab:config} its configuration.

\begin{table}[!htb]
\caption{Training data by stage. ``Replay / anchor'' is the share of each set whose only job is to hold earlier abilities in place.}
\label{tab:data}
\centering
\small
\begin{tabularx}{\textwidth}{L{0.20\textwidth}L{0.12\textwidth}YL{0.14\textwidth}}
\toprule
Stage & Size & Composition & Replay / anchor \\
\midrule
1. Self-distillation SFT & 14,378 examples & 6,452 instruction-following answers distilled from the thinking mode; 7,301 general answers self-sampled in non-thinking mode; 625 thinking-format examples & 50.8\% \\
2. GRPO & 5,573 prompts & Verifiable multi-constraint prompts kept after difficulty filtering & --- \\
3. Core-capability \dpop{} & 4,010 pairs & 3,105 core-capability pairs that pass the compliance check; 650 on-policy instruction-following pairs; 204 rewrite pairs; 51 system-constraint pairs & 16.2\% \\
4a. Handbook-QA \dpop{} & 4,293 pairs & 1,431 handbook-QA pairs; 2,862 pairs replayed from Stage~3 & 66.7\% \\
4b. OPSD with privileged information & 3,561 rows & 1,431 handbook-QA rows; 970 pipeline rows with a full or short student prompt; 1,160 anchor rows from seven other task families & 32.6\% \\
\bottomrule
\end{tabularx}
\end{table}

\begin{table}[!htb]
\caption{Training configuration. All LoRA stages use rank 64 and $\alpha = 128$ on all linear layers with the vision tower frozen. Batch size is the global effective batch.}
\label{tab:config}
\centering
\footnotesize
\begin{tabularx}{\textwidth}{L{0.1\textwidth}L{0.125\textwidth}L{0.16\textwidth}L{0.07\textwidth}L{0.13\textwidth}Y}
\toprule
Stage & Starts from & Objective & Tuning & Learning rate & Schedule \\
\midrule
1. SFT & Qwen3.8-27B & $\mathcal{L}_{\text{SFT}}$ & LoRA & $1\times10^{-4}$, cosine & 2 epochs (442 steps), batch 64, max length 4,096 \\
2. GRPO & Stage 1 & GRPO, KL coefficient 0.01, clip 0.2 & LoRA & $2\times10^{-5}$, constant & 100 steps of $16 \times 8$ samples, $T = 1.0$, up to 2,048 new tokens \\
3. Core-capability \dpop{} & Stage 2 & DPO ($\beta$ 0.1) $+\ 0.7\,\mathcal{L}_{\text{SFT}}$ & Full & $1\times10^{-6}$ to $5\times10^{-7}$, cosine, 5\% warm-up & 8 epochs (1,000 steps), batch 32, max length 5,120, weight decay 0.1 \\
4a. Handbook-QA \dpop{} & Stage 3 & Same as Stage 3 & Full & Same as Stage 3 & 1 epoch (135 steps) of a 2-epoch schedule, batch 32 \\
4b. OPSD & Stage 4a & $\mathcal{L}_{\text{OPSD}}$, $\beta$ 0.5, fully on-policy & LoRA & $1\times10^{-4}$, cosine & 2 epochs (298 steps) of a 3-epoch schedule, batch 24, $T = 0.7$, max length 16,384, up to 2,048 new tokens \\
\bottomrule
\end{tabularx}
\end{table}

After every LoRA stage the adapter is merged into the weights before the next stage begins. The maximum sequence length of Stage~4b is 16,384 tokens because the teacher prompt of a pipeline row places the reference draft last; with a shorter limit, right-truncation would silently remove the reference and leave a teacher that merely has the guidelines. Checkpoints within a stage were chosen using the offline benchmarks of Section~\ref{sec:eval} (see Section~\ref{sec:limitations}).

\paragraph{D.1 Decontamination of instruction-following data.}
All instruction-following data of Stages~1 and~2 is deduplicated against the diagnostic set, IFEval, and the IFBench test set by identifier and by $n$-gram overlap (13 word-grams for English, 20 character-grams for Chinese). Constraint phrasings are shared templates across training and test sets, so $n$-grams that occur in more than five candidates are treated as templates and ignored; comparing whole prompts would wrongly remove 78\% of one source.

\paragraph{D.2 Where thinking helps on the diagnostic set.}
For English prompts, thinking improves sentence-count constraints by 42 points, word-count constraints by 38, word-position constraints by 30, and keyword-frequency constraints by 29. Relative to Qwen3.5-27B, the non-thinking mode of Qwen3.8-27B regresses mostly in format and structure: highlighted sections, placeholders, JSON output, paragraph counts, and required endings. Non-thinking answers are also longer (a median of 182 Chinese characters against 146), which is consistent with the failures on length constraints.

\paragraph{D.3 Weight merging.}
\label{app:merge}
Because all the variants of Table~\ref{tab:objective} share a starting point, the Stage-2 model $\theta_2$, their weight deltas can be combined by task arithmetic \citep{taskarithmetic2023}. Scaling one delta trades instruction following for core-capability score almost linearly: $\theta_2 + 0.5\,\Delta_{\text{SFT}}$ gives an IFBench of 44.33 at a core-capability mean of 87.4, and $\theta_2 + 0.7\,\Delta_{\text{SFT}}$ gives 39.33 at 90.7. Combining two scaled deltas of full-parameter variants does better, 43.33 at 92.23, and adding them unscaled breaks workout-plan generation (38.67 at 85.3). None reaches Stage~3 itself, which has 49.00 at 91.77. Merging was useful for mapping the trade-off quickly, and it is not part of the released recipe.

\refstepcounter{section}
\pdfbookmark[1]{Appendix E. Protocol of the Revised-Guideline Test}{appendix-protocols}
\section*{Appendix E. Protocol of the Revised-Guideline Test}
\label{app:protocols}

Each revision contradicts one guideline of the handbook that the released model was trained on (Table~\ref{tab:override-protocol}). A revision is run on 40 Course-Gen-Hard requests to which the guideline applies, in the four settings of Table~\ref{tab:override}, one draft per request and setting: (a) \vfive{} with the short prompt and no revision; (b) \vfive{} with the short prompt and one sentence stating the revised guideline, appended to the system prompt of the calls the guideline concerns; (c) \vfive{} with the full prompt, in which the original guideline is rewritten to the revised one; (d) \vone{} as in (c). The outcome is whether the first draft satisfies the revised guideline, checked in code. To see whether a revision disturbs the rest of the draft, we also run QC with the original check removed and compare the first-pass rate of (b) with that of (a) on the same requests.

\begin{table}[H]
\caption{The four revisions of the revised-guideline test. Sentences are glossed in English; the prompts are in Chinese.}
\label{tab:override-protocol}
\centering
\footnotesize
\begin{tabularx}{\textwidth}{L{0.12\textwidth}L{0.2\textwidth}YL{0.25\textwidth}}
\toprule
Kind & Guideline in the handbook & Sentence added to the prompt & Check and request selection \\
\midrule
Preference: threshold & Entry level: at least 20 s of rest after a bilateral exercise & ``In this course, rest for at least 30 seconds after every bilateral exercise.'' & Every bilateral main-block exercise is followed by 30 s or more; entry-level requests \\
Preference: lexical & The word is allowed in titles & ``The title must not contain the word [\,\ldots].'' & Title does not contain the word; requests whose unrevised title contains it \\
Preference: dosing & Number of sets set by level and exercise type & ``Use exactly three sets for every exercise of the main block.'' & Every main-block exercise has three sets; requests at all levels \\
Principle: arrangement & Keep body positions continuous; avoid switching between standing and the floor & ``Alternate standing and floor exercises throughout the main block.'' & No two consecutive main-block exercises share a position class; requests whose candidates include both classes \\
\bottomrule
\end{tabularx}
\end{table}

\end{document}